\pdfoutput=1

\pdftrailerid{}
\documentclass{article}
\usepackage{microtype}
\usepackage{graphicx}
\usepackage{subcaption}
\usepackage{booktabs}
\usepackage{array}
\usepackage{tabularx}
\usepackage{placeins}
\newcolumntype{Y}{>{\centering\arraybackslash}X}
\usepackage[table]{xcolor}
\definecolor{tblhead}{HTML}{DDE9F2}
\definecolor{tblgroup}{HTML}{F0F5F9}
\definecolor{tblgroupink}{HTML}{28475C}
\definecolor{tblrule}{HTML}{B6C9D5}
\definecolor{tblours}{HTML}{E4F4F5}
\definecolor{tbloursink}{HTML}{085861}
\definecolor{tblwarn}{HTML}{762D15}
\definecolor{tblink}{HTML}{1A1A1A}

\usepackage{siunitx}
\newcommand{\ptone}[1]{\num[round-mode=places,round-precision=1]{#1}}
\newcommand{\pttwo}[1]{\num[round-mode=places,round-precision=2]{#1}}
\newcommand{\ptthree}[1]{\num[round-mode=places,round-precision=3]{#1}}
\newcommand{\ptpctsave}[1]{\num[round-mode=places,round-precision=0]{\fpeval{(1-(#1))*100}}\%}
\usepackage{xurl}
\usepackage{hyperref}

\usepackage[preprint]{icml2027}
\hypersetup{
  pdftitle={The Gauge of Low-Precision Fast Matrix Multiplication},
  pdfauthor={Shuxiao Xie, Shuyang Xie, Dezhi Ran, Wei Yang, Tao Xie},
  pdfsubject={Preprint},
  pdfkeywords={}
}

\usepackage{amsmath}
\usepackage{amssymb}
\usepackage{amsthm}
\theoremstyle{plain}
\newtheorem{theorem}{Theorem}
\newtheorem{proposition}{Proposition}
\newtheorem{lemma}{Lemma}

\icmltitlerunning{The Gauge of Low-Precision Fast Matrix Multiplication}

\makeatletter
\def\toptitlebar{\hrule height1pt \vskip .14in}
\def\bottomtitlebar{\vskip .12in \hrule height1pt \vskip .09in}
\newcommand{\printPreprintNotice}{%
  \global\icml@noticeprintedtrue
  {\let\thefootnote\relax
   \long\def\@makefntext##1{\parindent 0pt\noindent\raggedright\fontsize{7.4}{8.6}\selectfont ##1}%
   \footnotetext{%
     \textsuperscript{\textdagger}Correspondence to: Dezhi Ran \textless{}\href{mailto:dezhiran@pku.edu.cn}{dezhiran@pku.edu.cn}\textgreater{} and Tao Xie \textless{}\href{mailto:taoxie@pku.edu.cn}{taoxie@pku.edu.cn}\textgreater{}.\par
     \vspace{2pt}
     Tao Xie is also affiliated with the Key Laboratory of High Confidence Software Technologies (Peking University), Ministry of Education, China, the Shanghai Institute of Systems for Open Computing, China, and the School of Computer Science and Engineering, Southeast University, China.\par
     \vspace{2.5pt}
     \textit{Preprint.}%
   }}%
}
\makeatother

\newcommand{\preprinttitleblock}{%
  \icmltitle{The Gauge of Low-Precision Fast Matrix Multiplication}%
  \begin{center}
    {\normalsize\bfseries
      Shuxiao Xie\textsuperscript{1,2,3}\quad
      Shuyang Xie\textsuperscript{4}\quad
      Dezhi Ran\textsuperscript{5,2,\textdagger}\quad
      Wei Yang\textsuperscript{1,2,3}\quad
      Tao Xie\textsuperscript{1,2,3,6,\textdagger}%
    }\\[4pt]
    {\fontsize{7.3}{9.8}\selectfont
      \textsuperscript{1}College of Computer Science and Artificial Intelligence, Fudan University, Shanghai, China\\
      \textsuperscript{2}Beijing Tongming Lake Information Technology Application Innovation Center, Beijing, China\\
      \textsuperscript{3}Institute of Systems for Advanced Computing, Fudan University, Shanghai, China\hspace{1.0em}%
      \textsuperscript{4}Harbin Institute of Technology, Harbin, China\\
      \textsuperscript{5}Gaoling School of Artificial Intelligence, Renmin University of China, Beijing, China\hspace{0.9em}%
      \textsuperscript{6}School of Computer Science, Peking University, Beijing, China\par
    }
  \end{center}
  \vskip 0.08in
}

\begin{document}
\twocolumn[
  \preprinttitleblock
]
\printPreprintNotice

\begin{abstract}
Fast matrix multiplication can speed up LLM prefill by adding matrix blocks before multiplying, replacing eight block multiplications with seven.
Each input row represents a token, so adding a large row to a small one in FP8 lets rounding corrupt the small row.
Under a rounding-error model, we prove why this error grows with the size mismatch and why averaging squared error over the entire matrix hides it.
To fix this error while keeping the multiplication savings, our method first normalizes each row before mixing and restores its scale afterward, removing the mismatch without changing the exact product.
Second, because equivalent block-mixing formulas compute the same product with different rounding errors, we calibrate each layer's mixing coefficients offline to further reduce quantization error.
Fusing row scaling and sharing input transforms across linear layers with the same input keeps runtime overhead negligible.
Across eight 6B--14B models, our method cuts long-context FP8 KL divergence from BF16 outputs by about \ptpctsave{0.6519} in aggregate over baseline fast FP8, with similar reductions in emulated MXFP8 and NVFP4.
On NVIDIA H20 GPUs, our FP8 deployment cuts prefill latency across all eight models by about \ptpctsave{0.9496} over fused standard FP8.
\end{abstract}

\section{Introduction}\label{sec:intro}

Large language models often use FP8 weights and activations to speed up prompt processing, or prefill \citep{micikevicius2022formats,kurtic2024give}.
To accelerate prefill beyond lower precision, Strassen-style fast matrix multiplication sums matrix blocks before multiplying and recombines seven block products so unwanted cross terms cancel, recovering the result of eight \citep{strassen1969,winograd1971}.
A balanced fixed scheme \citep{dumas2024strassen} provably minimizes an error criterion based solely on its coefficients and lowered prediction loss over classic Strassen in FP8 \citep{xie2026fast}.
Yet in our long-context tests, this fixed scheme still yields KL divergence from BF16 outputs several times higher than standard FP8.

\begin{figure*}[t]
\centering
\includegraphics{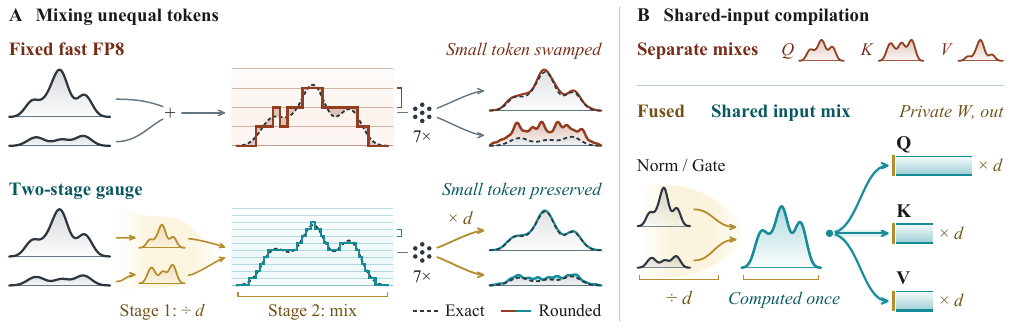}
\caption{Two-stage gauge conditioning (schematic). (A)~Row scaling ($\div d$, $\times d$) and calibrated block mixing protect smaller tokens in fast FP8. (B)~Scaling fuses into Norm/Gate, while unequal-width Q, K, and V share one input mix.}
\label{fig:overview}
\end{figure*}

A key source of this gap is that each row represents a token, and token magnitudes vary widely across a prompt \citep{dettmers2022llm,xiao-efficient-2023,sun2024massive,andersen2026strassen}.
Standard multiplication handles rows independently, whereas fast multiplication sums blocks and pairs distinct tokens \citep{xie2026beyond}.
When FP8 rounds the sum of two rows with disparate $L_2$ norms, an error small relative to the larger row remains on the smaller token after recombination and can overwhelm it (Figure~\ref{fig:overview}A, top).
Under a rounding-error model for this balanced scheme, we prove that a pair's expected row-relative squared error grows with the larger-to-smaller norm ratio.
Summing squared errors across rows cancels this mismatch out of the matrix total, showing why whole-matrix bounds \citep{ballard2015improving} miss severe damage to individual tokens.

We can curb this damage without losing multiplication savings because different ways of scaling rows and combining blocks compute the same exact product yet round differently in FP8 \citep{Bini_1980}.
We call this choice of row scales and mixing coefficients a layer's \emph{gauge}, and select it in two stages.
First, we divide each activation row by a scale proportional to its $L_2$ norm before mixing and multiply it back after recombination, removing the mismatch term at bounded total-error cost (Figure~\ref{fig:overview}A, bottom).
Even with equalized row norms, correlated blocks still reinforce or nearly cancel when combined, so our second stage calibrates each layer's activation, weight, and output mixing coefficients offline on sample prompts to cut predicted rounding error, adopting a fit only when its predicted gain clears a threshold.

Calibrating each layer independently prevents layers sharing an input from reusing activation block sums \citep{andersen2026strassen}, hurting GPU speed.
We therefore calibrate co-input layers jointly, such as attention's query, key, and value projections, so they share one activation-mixing transform even across different output widths, while each keeps its own weight and output coefficients.
We also fuse row-scale computation into the preceding normalization or gating operation to avoid an extra memory pass (Figure~\ref{fig:overview}B).

Our two-stage method also extends to newer formats such as MXFP8 and NVFP4, where each small block of values shares one scale \citep{rouhani2023microscaling,nvidia2025pretraining}.
Applying our transforms naively, however, can cause activations to clip inside their blocks or let a large mixed weight distort other channels sharing its scale.
By setting the row-scaling factor accordingly and keeping weight blocks within single channels, we handle both effects and transfer our method cleanly beyond FP8.

Across eight 6B--14B models, our method reduces KL divergence from BF16 over the fixed balanced scheme in FP8 and in emulated MXFP8 and NVFP4.
On long PG-19 prompts \citep{rae2019compressive}, one FP8 deployment cuts aggregate KL by about \ptpctsave{0.6519}, lowering the ratio to similarly fused standard FP8 from \ptone{4.4900}$\times$ to \ptone{2.9273}$\times$.
On 5-shot MMLU \citep{hendrycks2020measuring} across five models, accuracy improves over the fixed scheme and trails BF16 by only \pttwo{0.325} percentage points.
On NVIDIA H20 GPUs, the same deployment lowers prefill latency by about \ptpctsave{0.9496} compared with fused standard FP8, adding virtually no overhead over the fixed fast scheme.

In summary, we make three contributions:
\begin{itemize}
\item \textbf{Row-level error law (\S\ref{sec:law}).} We explain why token-size mismatch breaks fast FP8, prove $L_2$ row scaling removes it, and verify this on Hopper FP8.
\item \textbf{Gauge conditioning and formats (\S\ref{sec:compile},~\S\ref{sec:formats}).} We fuse row scaling with shared-input calibration across unequal widths and extend it to MXFP8 and NVFP4.
\item \textbf{End-to-end evaluation (\S\ref{sec:eval}).} We show FP8 KL recovery, MMLU accuracy, and H20 speedups across coverages.
\end{itemize}

\section{Why Fast FP8 Fails and How to Scale Rows}\label{sec:law}

\subsection{One-Level Fast FP8 and Token-Row Pairing}\label{sec:law-setup}

Consider a linear layer $C = AB$ with token activations $A \in \mathbb{R}^{M \times K}$ (rows $a_m$) and weights $B \in \mathbb{R}^{K \times N}$.
One level of $2 \times 2$ fast multiplication partitions $A, B$ into blocks $A_{i,k}, B_{k,j}$ ($i,j,k \in \{0,1\}$) and replaces eight block products with seven via $2 \times 2$ coefficient matrices $(U_r, V_r, W_r)_{r=1}^{7}$:
\begin{equation}\label{eq:bilinear}
\begin{aligned}
\tilde{A}_r &= \sum_{i,k} (U_r)_{i,k} A_{i,k}, \qquad
\tilde{B}_r = \sum_{k,j} (V_r)_{k,j} B_{k,j}, \\
C_{i,j} &= \sum_{r=1}^{7} (W_r)_{i,j} \tilde{A}_r \tilde{B}_r.
\end{aligned}
\end{equation}
Unlike standard FP8, which rounds unmixed blocks before FP32 accumulation, fast FP8 rounds $\tilde{A}_r$ and $\tilde{B}_r$ first.

Splitting the sequence axis in half pairs token $m$ with $m + M/2$ ($1 \le m \le M/2$) inside every $\tilde{A}_r$ mixing both block rows \citep{andersen2026strassen,xie2026beyond}.
Because LLM token magnitudes vary sharply across a prompt \citep{sun2024massive,yu2024super}, FP8 rounding on a mismatched pair follows the larger row's scale; recombination cancels that token's exact signal from the smaller row, leaving its rounding residual behind (Figure~\ref{fig:overview}A).

To compare this residual against standard FP8 \citep{Mary_2025}, we model FP8 rounding as small zero-mean noise \citep{castro2025error}---uncorrelated across entries, activations, weights, and the seven products---whose variance scales with each quantized row's mean-square magnitude, keeping leading-order terms.
For closed-form constants, we further assume positive-norm rows split energy evenly across the two halves of $K$ and distinct blocks are uncorrelated with equal weight-block energy (Appendix~\ref{app:proofs}), and test this idealized model directly on Hopper FP8 hardware in \S\ref{sec:law-scaling}.

\subsection{Row-Level Error Law and Whole-Matrix Blindness}\label{sec:law-theorem}

To cover both unscaled and row-scaled fast FP8 together, scale row $m$ of $A$ by $d_m^{-1}$ before mixing and restore $d_m > 0$ on output row $m$, preserving $C = D(D^{-1}A)B$ with $D = \mathrm{diag}(d_1,\dots,d_M)$ \citep{ballard2015improving}.
Under our relative-noise model, standard FP8 quantizes each row independently and is invariant to $d_m$; fast FP8, by contrast, depends on each pair's scaled-energy ratio and mismatch factor:
\begin{equation}\label{eq:cpair}
q_m = \frac{\|a_m\|_2^2 / d_m^2}{\|a_{m+M/2}\|_2^2 / d_{m+M/2}^2}, \quad
c_{\mathrm{pair}}(m) = \frac{q_m + q_m^{-1}}{2}.
\end{equation}
Here $c_{\mathrm{pair}}(m) \ge 1$ equals $1$ precisely at equal scaled energies ($q_m = 1$) and grows asymptotically linearly for large energy ratios.

\begin{theorem}[Row-level error law and whole-matrix blindness; proof in Appendix~\ref{app:proofs}]\label{thm:law}
Under the model of \S\ref{sec:law-setup}, let $\rho_m = \mathbb{E}\|\Delta C_{m,:}\|_2^2 / \mathbb{E}\|\Delta C^{\mathrm{std}}_{m,:}\|_2^2$ be the fast-to-standard expected error ratio on row $m$ (equally the row-relative ratio, since $\|C_{m,:}\|_2^2$ cancels).
\textbf{(i)~Per-row law.} For any exact rank-7 scheme $(U,V,W)$ with own-row and partner-row energy sensitivities $S_i, X_i \ge 0$ for block row $i \in \{0,1\}$ (Appendix~\ref{app:proofs}), paired rows ($1 \le m \le M/2$) satisfy $\rho_m = (S_0 + X_0 q_m^{-1})/4$ and $\rho_{m+M/2} = (S_1 + X_1 q_m)/4$.
\textbf{(ii)~Balanced two-constant law.} Whenever $X_0 = X_1 = X$, the pair mean $\bar{\rho}_m = (\rho_m + \rho_{m+M/2})/2$ equals $\Phi/8 + (X/4)(c_{\mathrm{pair}}(m) - 1)$, where $\Phi = \sum_r \|U_r\|_F^2\|V_r\|_F^2\|W_r\|_F^2$. For the balanced scheme of \citet{dumas2024strassen}, which attains the minimum $\Phi_{\mathrm{iso}} = 200/9$ over equivalent schemes \citep{turner2021l2minimal,xie2026fast},
\begin{equation}\label{eq:law-bal}
\bar{\rho}_m = \frac{25}{9} + \frac{7}{6}\bigl(c_{\mathrm{pair}}(m) - 1\bigr).
\end{equation}
\textbf{(iii)~Whole-matrix blindness.} When $S_0 = S_1$ and $X_0 = X_1$, under either no scaling ($d_m = 1$) or equalized energies ($q_m = 1$), the pair's summed expected squared error depends only on its total input energy $\|a_m\|_2^2 + \|a_{m+M/2}\|_2^2$, independent of the raw pair energy ratio $\|a_m\|_2^2 / \|a_{m+M/2}\|_2^2$ (and thus of unscaled mismatch).
\end{theorem}

\begin{figure*}[t]
\centering
\includegraphics{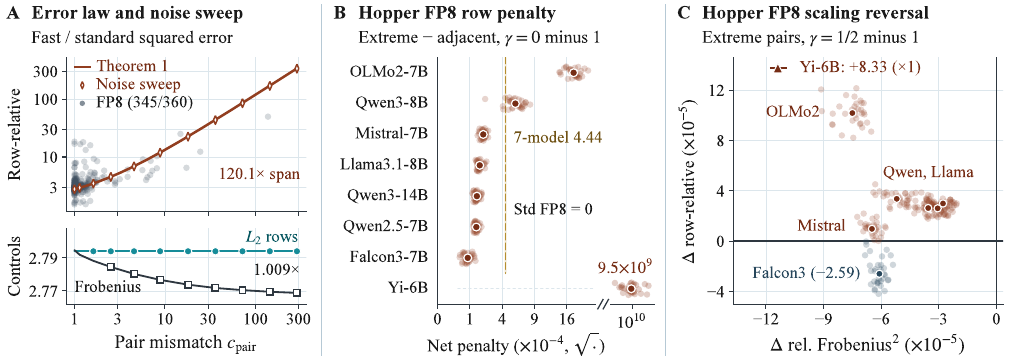}
\caption{Error law and Hopper FP8 checks (32 PG-19 prompts; dots: prompts, circles: means). (A)~Noise sweep and FP8 medians (15 Yi-6B $> 10^4$). (B)~Net pairing penalty (band: 7-model 95\% CI). (C)~$\gamma = 1/2$ vs.\ $1$ lowers Frobenius$^2$ but raises row-relative error (7/8).}
\label{fig:law}
\end{figure*}

For a smaller token ($q_m \ll 1$), the partner term $X_0 q_m^{-1}$ dominates its relative error.
Converting back to absolute squared error multiplies by $\|a_m\|_2^2$ and cancels that small denominator, hiding the mismatch in whole-matrix norms \citep{ballard2015improving}.
Across a two-order-of-magnitude synthetic $c_{\mathrm{pair}}$ sweep at $d_m = 1$ (Figure~\ref{fig:law}A; Appendix~\ref{app:proofs}), mean row-relative error climbs $120.1\times$ while the global Frobenius ratio moves by $1.0094\times$.

Note that $25/9$ is an idealized isotropic second-moment baseline rather than a KL lower bound: calibrated schemes can beat it on correlated layers (\S\ref{sec:compile}), and non-symmetric schemes follow part~(i).
For the balanced base scheme, Eq.~\eqref{eq:law-bal} points straight to Stage~1.

\subsection{Optimal Row Scaling and Hopper FP8 Verification}\label{sec:law-scaling}

Under our noise model, choosing row scales $d_m$ that set $q_m = 1$ removes pair mismatch without affecting standard FP8.
Consider power-law scales $d_m \propto \|a_m\|_2^{\gamma}$ with norm exponent $\gamma$ (any shared constant cancels in $q_m$; \S\ref{sec:formats}), which give $q_m = (\|a_m\|_2^2 / \|a_{m+M/2}\|_2^2)^{1-\gamma}$ and expose a direct tradeoff between per-token and whole-matrix error.

\begin{proposition}[Minimax optimality of $L_2$ scaling among power laws; proof in Appendix~\ref{app:proofs}]\label{prop:minmax}
Define a rule's regret under a metric as its expected error divided by that metric's optimal expected error. Under the balanced scheme of Theorem~\ref{thm:law} and power-law scales $d_m \propto \|a_m\|_2^{\gamma}$:
\textbf{(i)}~$L_2$ scaling ($\gamma = 1$) uniquely minimizes~\eqref{eq:law-bal} across unequal pairs by setting $c_{\mathrm{pair}}(m) \equiv 1$, and is the only power law with bounded worst-case row-relative regret over arbitrary norm ratios. Its worst-case expected squared Frobenius regret is sharply bounded by $\tfrac{50}{29} \approx \pttwo{1.7241}$ (approached as the norm ratio diverges).
\textbf{(ii)}~Square-root scaling ($\gamma = 1/2$) minimizes expected squared Frobenius error, but incurs unbounded worst-case row-relative regret.
\end{proposition}

Whole-matrix error weights larger rows more heavily, so $\gamma = 1/2$ only halves the log energy mismatch and leaves small tokens exposed.
Classical $L_\infty$ row-max scaling \citep{ballard2015improving}, $d_m = \|a_m\|_\infty$, equalizes peak entries rather than $L_2$ norms and empirically worsens aggregate FP8 KL over unconditioned fast FP8 (\S\ref{sec:eval}).
Since per-row scaling must run independently of pairing (Appendix~\ref{app:proofs}), we adopt $L_2$ scaling ($\gamma = 1$) as Stage~1.

We test these predictions under deterministic Hopper FP8 rounding (\texttt{deep\_gemm}; \citealp{deepgemm2025}) across all eight 6B--14B models (Appendix~\ref{app:eval}).
From identical BF16 inputs, we measure how much pairing the largest and smallest tokens (\emph{extreme pairing}) increases FP32-referenced squared error over pairing similar-norm tokens (\emph{adjacent pairing}), unpermuting outputs afterward.
Subtracting the row-scaled ($\gamma = 1$) increase from the plain unscaled ($\gamma = 0$) increase isolates the net mismatch penalty.
Standard FP8 shows exact net difference-in-differences 0.0000 on 8/8 models, whereas fast FP8 incurs a positive net row-relative penalty on all 8/8 models and every prompt mean (Figure~\ref{fig:law}B); excluding Yi-6B, where near-zero reference rows inflate the raw average, the seven-model mean is $+4.438 \times 10^{-4}$ (95\% CI $[4.308, 4.563] \times 10^{-4}$).

Under extreme pairing on the row-scaled path, switching from $\gamma = 1$ to $\gamma = 1/2$ lowers global squared Frobenius error on all eight models (mean $-5.755 \times 10^{-5}$) while worsening mean row-relative error on 7/8 models (all except Falcon3-7B; Figure~\ref{fig:law}C), and the pairing test's net global Frobenius change is negative.
Even with equalized row norms, however, correlated blocks still amplify or cancel when mixed; \S\ref{sec:compile} addresses this next.

\section{Two-Stage Gauge Conditioning and Shared-Input Compilation}\label{sec:compile}

\begin{figure*}[t]
\centering
\includegraphics{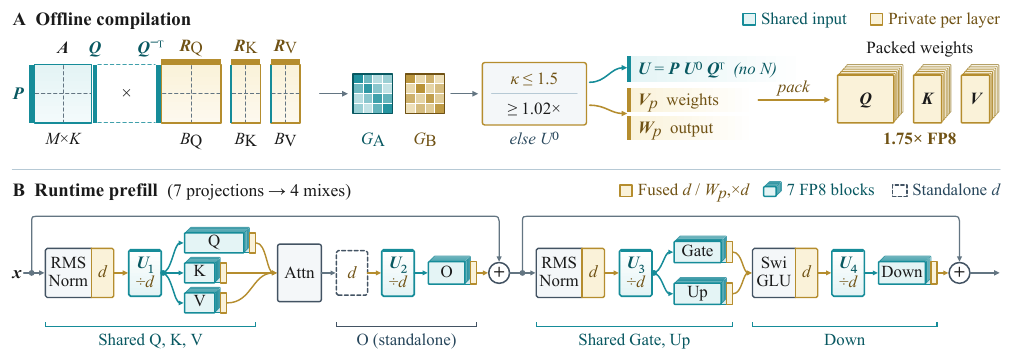}
\caption{Shared-input compilation and runtime dataflow. (A)~Co-input layers fit shared $U$ and private $(V_p, W_p)$, pre-packing weights offline. (B)~In a pre-norm layer, four mixes serve seven projections while Norm/SwiGLU and output recombination fuse row scaling.}
\label{fig:compile}
\end{figure*}

Our method pairs Stage~1's online $L_2$ row scaling (\S\ref{sec:law}) with Stage~2's offline calibration of each layer's mixing coefficients (\S\ref{sec:compile-calib}).
We compile both stages together (\S\ref{sec:compile-shared}) so co-input layers share one activation mix while most Stage-1 scaling folds into upstream kernels (Figure~\ref{fig:compile}).

\subsection{Offline Bounded Basis Calibration}\label{sec:compile-calib}

Even after Stage~1 equalizes row norms, the fixed base scheme $(U^0, V^0, W^0)$ of \citet{dumas2024strassen} is only one exact way to combine blocks.
Transforming the $2 \times 2$ blocks of $A$ and $B$ inversely preserves the exact product while changing the seven sums rounded in FP8 \citep{degroote1978varieties2,Bini_1980,Karstadt_2020,vermeylen2023stability,schwartz-alt-basis}.
Any invertible $2 \times 2$ matrices $P, Q, R$ yield an exact scheme:
\begin{equation}\label{eq:gauge-action}
\begin{aligned}
U_r &= P U_r^0 Q^\top, \qquad V_r = Q^{-\top} V_r^0 R^\top, \\
W_r &= P^{-\top} W_r^0 R^{-1} \qquad (r = 1,\dots,7).
\end{aligned}
\end{equation}
Here $P$, $Q$, and $R$ mix block rows, the two halves of $K$, and output columns, canceling exactly in the final product.

For uncorrelated, equal-energy blocks, the base scheme already minimizes the error score $\Phi$ of \S\ref{sec:law} \citep{turner2021l2minimal,xie2026fast}.
Real layers have correlated blocks of unequal energy: adding aligned blocks widens their range and coarsens FP8 rounding, while subtracting similar ones nearly cancels the signal.
On a few calibration prompts, we record $4 \times 4$ block inner-product tables $G_A$ (normalized activations) and $G_B$ (weights) and weight $\Phi$ by those energies:
\begin{equation}\label{eq:proxy}
\hat{\Phi}(U,V,W) = \sum_{r=1}^{7} \bigl(u_r^\top G_A u_r\bigr)\bigl(v_r^\top G_B v_r\bigr)\|W_r\|_F^2,
\end{equation}
where $u_r, v_r \in \mathbb{R}^4$ flatten $U_r, V_r$, giving each product's mixed activation and weight energy (recovering $\Phi$ at $G_A = G_B = I_4$).

Because $G_A$ and $G_B$ are $4 \times 4$ summaries, fitting $(P, Q, R)$ against $\hat{\Phi}$ leaves model weights fixed and runs cheaply offline (\S\ref{sec:eval}).
However, overly stretched $P, Q, R$ can amplify noise on unseen prompts, so we keep each matrix near a rotation by capping its condition number at $\kappa_{\max} = 1.5$ ($\kappa_{\max} = 1$ gives pure rotations; Appendix~\ref{app:compile}).
Under independent calibration, a layer adopts its fit only when $\hat{\Phi}$ improves by at least $1.02\times$ over the base scheme, else falling back to Stage~1.
On disjoint validation prompts across all eight models, larger predicted drops in $\hat{\Phi}$ track larger measured Hopper FP8 gains (\S\ref{sec:eval}, Appendix~\ref{app:compile}).

\subsection{Shared-Input Compilation and Fused Execution}\label{sec:compile-shared}

Tuning $(P, Q, R)$ separately per layer gives different activation transforms to layers reading the same input, forcing the GPU to remix identical activations.
In Eq.~\eqref{eq:gauge-action}, however, $U_r = P U_r^0 Q^\top$ depends only on $(P, Q)$ and never touches output width $N$.
For each co-input group, we fit one shared $(P, Q)$ jointly with a private $R_p$ per layer $p$; unless the shared fit clears the $1.02\times$ gate on both group average and regularized objective over keeping $U^0$ with individually accepted private $R_p$, the group retains $U^0$ and those accepted $R_p$ (Appendix~\ref{app:compile}).

To keep $U$ identical across a group, we normalize each shared $U_r$ and absorb its scale into each layer's private $(V_p, W_p)$, leaving both the exact product and $\hat{\Phi}$ unchanged.
Because $N$ never enters $U$, unequal-width grouped-query projections \citep{ainslie2023gqa} share one mix, cutting seven projections per Transformer layer \citep{vaswani2017attention} to four input mixes: Q/K/V, gate/up, attention output, and MLP down.
Appendix~\ref{app:compile} verifies algebraic exactness, bit-for-bit reuse parity, and runtime liveness checks; \S\ref{sec:eval} compares shared and per-layer accuracy.

Running both stages naively would add two memory passes: re-reading activations for Stage-1 norms and mixing Stage-2 weights at prefill (Figure~\ref{fig:compile}B).
Because most layers follow RMSNorm \citep{zhang2019root} (or post-norm residual addition) or SwiGLU gating \citep{shazeer2020glu}, those upstream kernels compute $(d_m, d_m^{-1})$ in registers alongside their outputs; only attention output and post-norm layer~0 need a separate scale pass.
Each activation-mixing kernel then reads each tile once, applies $d_m^{-1}$ and $U$ in registers, and quantizes all seven blocks to FP8 for reuse.

Because each layer's calibrated $V_p$ is fixed offline, we precompute and pack its seven mixed FP8 weight blocks $\tilde{B}_{p,r}$ once.
Pre-packing eliminates runtime weight mixing at an exact $7/4 = \pttwo{1.7500}\times$ packed projection weight footprint relative to standard FP8.
At prefill, each layer runs one grouped seven-block FP8 GEMM, then recombines outputs with $W_p$ and restores $d_m$ in registers.
Folding $d_m$ restoration into output recombination keeps conditioning overhead near zero against an unscaled fixed-fast kernel, leaving activation mixing and output recombination as the sole extra memory passes on fused layers (\S\ref{sec:eval-speed}).

Prior fast-matmul compilers optimize fixed schedules and fusion \citep{boyer2009memory,benson2014framework,Huang_2016,Jangda_2026,zhu2026falcongemm}; closest to our runtime, \citet{andersen2026strassen} folds RMSNorm or SwiGLU and reuses fixed Strassen--Winograd sums across gate/up and equal-width multi-head attention on Apple Silicon.
Our compiler keeps that four-group reuse and upstream fusion while adapting shared input and private output mixes across unequal-width GQA.
Because both stages reshape values before quantization, they can cause clipping or disturb shared-scale weights in MXFP8 and NVFP4 (\S\ref{sec:formats}).

\section{How Gauges Interact with Block-Scaled Formats}\label{sec:formats}

\begin{figure*}[t]
\centering
\includegraphics{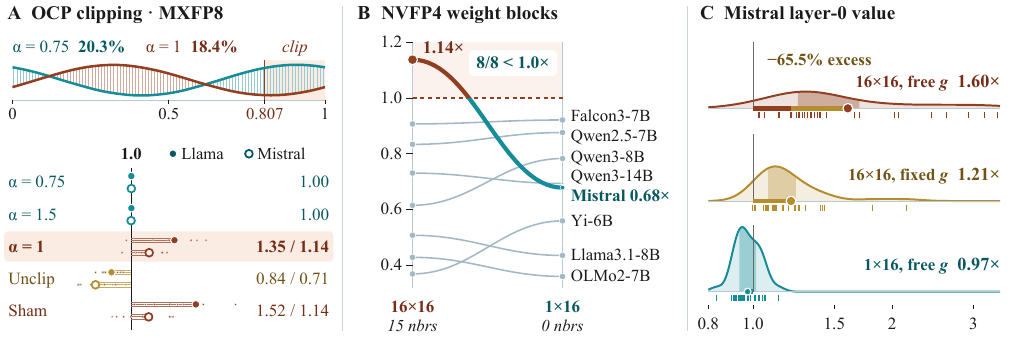}
\caption{Block-scaled format interactions (FP32 emulation). (A)~Llama phase density and KL vs.\ $\alpha = 0.75$ (8 books; dots: books, circles: aggregate; Unclip/Sham at $\alpha = 1$). (B)~KL vs.\ fixed fast (64 books; \emph{nbrs} at fixed~$g$). (C)~KL vs.\ Stage~1 (32 books, log scale).}
\label{fig:formats}
\end{figure*}

Hopper FP8 pairs each activation block with a continuous FP32 scale fitted to its maximum \citep{deepseekai2024deepseek}, so rescaling every row by a constant leaves rounding largely unchanged.
Newer microscaling formats such as MXFP8 and NVFP4 instead share a low-precision scale across each block of 32 or 16 values, with much coarser 4-bit spacing in NVFP4 \citep{rouhani2023microscaling,nvidia2025pretraining}.
Evaluating these formats via FP32 emulation reveals two interactions with our gauge and a simple default for each (Figure~\ref{fig:formats}).

\subsection{Power-of-Two Clipping and the Choice of $\alpha$}\label{sec:formats-clip}

In Stage~1 (\S\ref{sec:law}), dividing every row by $d_m = \|a_m\|_2 / \alpha$ leaves our pair-balance law unchanged for any shared constant $\alpha > 0$.
Under OCP microscaling \citep{rouhani2023microscaling}, however, each block's scale is a power of two set by rounding down the block maximum's exponent with a format-specific offset.
When a block's maximum lands near the upper end of a power-of-two interval, its scaled value overshoots the format's ceiling and clips \citep{tseng2025training,yu2026mxattention}.
Doubling $\alpha$ shifts every scale by one step and leaves quantized blocks unchanged in an ideal power-of-two quantizer, whereas varying $\alpha$ within a factor of two changes which entries clip (Appendix~\ref{app:formats}).

On emulated OCP MXFP8, raw clip counts are misleading: $\alpha = 1$ clips slightly fewer blocks than $\alpha = 0.75$ on Llama-3.1-8B yet produces noticeably higher KL, while $\alpha = 1.5$ matches $\alpha = 0.75$ as periodicity predicts (Figure~\ref{fig:formats}A).
Restoring only the clipped entries removes this KL spike, whereas restoring equally many largest unclipped entries does not (same pattern on Mistral-7B; Appendix~\ref{app:formats}).
We therefore fix $\alpha = 0.75$ across all experiments.

\subsection{Weight-Tile Coupling: 2D Tiles vs.\ 1D Blocks}\label{sec:formats-tile}

While $\alpha$ governs clipping inside an activation block, Stage~2's weight mixing pairs output channels before quantization and interacts with how weight scales group channels \citep{nvidia2025pretraining,chen2025tetrajet,panferov2026quartet}.
In training recipes that use square $16 \times 16$ weight tiles for transpose consistency, a large mixed weight in one channel can inflate the shared scale for all 15 neighboring channels in its tile.
In 4-bit NVFP4, which has only eight non-negative levels, inflating the shared scale readily pushes neighboring weights to coarser values or zero.
Native 1D $1 \times 16$ blocks instead give each output channel its own local scale, isolating neighbors whenever NVFP4's tensor-wide scale is fixed, though shifts in that global scale still couple channels across the layer \citep{gu2026chalice}.

On Mistral-7B under emulated NVFP4, square $16 \times 16$ weight tiles worsen opening-window KL over the fixed fast scheme, whereas native $1 \times 16$ blocks flip the same per-layer gauges into a gain (Figure~\ref{fig:formats}B).
Isolating the dominant site (layer~0's value projection) confirms that both global scale shifts and within-tile coupling contribute under square tiles, whereas native $1 \times 16$ blocks with free global scale remove the regression (Figure~\ref{fig:formats}C; Appendix~\ref{app:formats}).

With $\alpha = 0.75$ and native 1D weight blocks, the FP8 gauges from \S\ref{sec:compile} transfer without refitting to emulated MXFP8 and NVFP4 (\S\ref{sec:eval}).

\section{Experimental Evaluation}\label{sec:eval}

We evaluate one deployed FP8 configuration pairing Stage~1 ($\gamma = 1$, $\alpha = 0.75$) with Stage~2 shared-input gauges across eight open-weight 6B--14B models from six families (setup in Appendix~\ref{app:eval}).
Our primary quality metric is whole-window KL divergence from BF16 outputs on 4,096-token passages from 128 held-out PG-19 books \citep{rae2019compressive}, alongside 5-shot MMLU \citep{hendrycks2020measuring} and out-of-domain corpora.
We aggregate ratios by geometric mean under the same Hopper FP8 kernel path against two baselines: the unconditioned balanced fast scheme \citep{dumas2024strassen} and symmetrically fused standard FP8.

\subsection{Long-Context FP8 Quality and Ablations}\label{sec:eval-acc}

\begin{figure*}[t]
\centering
\includegraphics{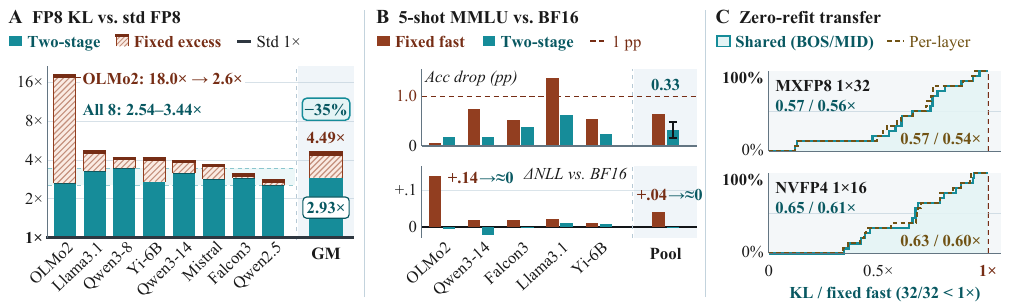}
\caption{Quality across models and formats. (A)~FP8 KL vs.\ fused standard FP8 (128 PG-19 books, 4,096 tokens). (B)~5-shot MMLU vs.\ BF16 (5 models, \num[group-digits=integer,group-separator={,}]{12913} items; whisker: pooled 95\% CI). (C)~FP32-emulated MXFP8 and NVFP4 ECDFs (64 books, BOS/MID).}
\label{fig:quality}
\end{figure*}

Two-stage gauge conditioning cuts aggregate FP8 KL divergence from BF16 by about \ptpctsave{0.6519} relative to fixed fast FP8, improving every evaluated model (Figure~\ref{fig:quality}A).
KL for the next token beyond the prompt falls to \ptthree{0.6750}$\times$ overall, improving on seven of eight models.
Fixed fast FP8 degrades erratically across architectures and spikes by an order of magnitude above standard FP8 on OLMo2-7B, whereas our method pulls all eight models into one narrow band, lowering the ratio to fused standard FP8 from \ptone{4.4900}$\times$ to \ptone{2.9273}$\times$.
Even excluding OLMo2-7B, aggregate KL still drops across the remaining seven models (\pttwo{0.8068}$\times$; Appendix~\ref{app:eval}).

Table~\ref{tab:ablations} breaks down each stage, shared-input compilation, and simpler scaling baselines.
Stage~2 alone---either reusing Stage-1 gauges or refitted on unscaled inputs---yields smaller reductions, while Stage~1 supplies most of the FP8 KL gain and Stage~2 adds a further drop on seven of eight models (Appendix~\ref{app:eval}).
On validation data across all eight models, the offline score $\hat{\Phi}$ strongly ranks real Hopper FP8 layer gains, with Spearman $\rho = \pttwo{0.7359}$ on conditioned projections and \pttwo{0.860} overall including fallback units (Appendix~\ref{app:compile}).
Sharing activation mixes stays within noise of per-layer calibration, while beating fixed input mixes with gated private output transforms on all eight models.

\begin{table}[t]
\centering
\caption{FP8 ablations (top, 128 books), baselines/$\gamma$-sweep (64 books), and OOD (64 spans; GM KL ratio, $<1$ favors numerator).}
\label{tab:ablations}
\footnotesize
\renewcommand{\arraystretch}{1.12}
\setlength{\tabcolsep}{1.5pt}
\begin{tabularx}{\columnwidth}{Xlr}
\toprule
\textbf{Method / Variant} & \textbf{Denominator} & \textbf{KL Ratio} \\
\midrule
Stage~2 (fixed, refit) & Fixed fast & \ptthree{0.9561}, \ptthree{0.8939} \\
Stage~1 ($L_2$ rows) & Fixed fast & \ptthree{0.6747} \\
\rowcolor{tblours}\textcolor{tbloursink}{\textbf{Two-stage (ours)}} & \textcolor{tbloursink}{\textbf{Fixed fast}} & \textcolor{tbloursink}{\textbf{\ptthree{0.6519}}} \\
\quad Two-stage (ours) & Stage~1 only & \ptthree{0.9663} \\
\quad Two-stage (ours) & Fixed $U^0$ + gated $R_p$ & \ptthree{0.9702} \\
\quad Two-stage (ours) & Per-layer gauges & \ptthree{1.0127} \\
\midrule
Two-stage (ours) & Row-max & \ptthree{0.4486} \\
Two-stage (ours) & Channel scaling & \ptthree{0.7468} \\
Two-stage (ours) & Power-of-two & \ptthree{0.9051} \\
Two-stage (ours) & Sort-$L_2$ & \ptthree{0.9238} \\
Two-stage (ours) & Sort-$L_2$ + ours & \ptthree{1.0271} \\
\midrule
$\gamma = 0.5, 0.75, 1$ & Fixed fast & \ptthree{0.6740},\,\ptthree{0.6263},\,\ptthree{0.6318} \\
OOD: C4, WikiText-2 & Fixed fast & \ptthree{0.6659}, \ptthree{0.6783} \\
\bottomrule
\end{tabularx}
\end{table}

Simpler scaling rules fall short (Table~\ref{tab:ablations}).
Ballard-style row-max scaling \citep{ballard2015improving} performs worse than unconditioned fast FP8, while our method beats power-of-two row scales and norm-sorted pairing alone in aggregate, as well as SmoothQuant-style channel scaling \citep{xiao2022smoothquant} on five of eight models.
Adding runtime sorting on top of our gauges trims KL slightly at a \ptone{2.301}\% prefill latency cost.
Sweeping the exponent reflects Proposition~\ref{prop:minmax}'s minimax trade-off: $\gamma = 1$ beats global-Frobenius $\gamma = 1/2$, while $\gamma = 0.75$ shows no reliable aggregate gain (CI crosses $1$) and degrades two models sharply.
Without refitting, the same gauges also cut KL on all eight models on C4 \citep{raffel2019exploring} and WikiText-2 \citep{merity-pointer-2016} (Table~\ref{tab:ablations}).

\subsection{Downstream 5-Shot MMLU}\label{sec:eval-mmlu}

On \num[group-digits=integer,group-separator={,}]{12913} held-out 5-shot MMLU items across five models, our FP8 deployment raises pooled accuracy over fixed fast FP8 by $+0.327$~pp (Figure~\ref{fig:quality}B), with Stage~2 adding $+0.24$~pp beyond Stage~1 and improving all five models (Appendix~\ref{app:eval}).
Pooled accuracy stays well within $1$~pp of BF16, trailing by \pttwo{0.325}~pp (vs.\ \pttwo{+0.090}~pp for fused standard FP8).
Gold-option NLL improves on every model by $-0.0431$~nats on average ($-0.0008$~nats from BF16).
Even on OLMo2-7B, where accuracy dips slightly below fixed fast, gold-option likelihood recovers sharply.

\subsection{Transfer to Block-Scaled Formats}\label{sec:eval-formats}

Paired with $\alpha = 0.75$ and native 1D weight blocks (\S\ref{sec:formats}), our FP8 gauges transfer without refitting to emulated MXFP8 and NVFP4 on 64 PG-19 books (opening BOS and middle MID windows; Figure~\ref{fig:quality}C).
Both shared and per-layer gauges beat fixed fast across all 32 model--format--window cases.
Shared gauges cut aggregate KL to \pttwo{0.5614}--\pttwo{0.5721}$\times$ on MXFP8 and \pttwo{0.6070}--\pttwo{0.6471}$\times$ on NVFP4, well beyond Stage~1 (\pttwo{0.606}--\pttwo{0.621}$\times$ and \pttwo{0.665}--\pttwo{0.726}$\times$; Appendix~\ref{app:eval}).
Although per-layer gauges keep a small margin on most cells, shared gauges capture nearly the full gain and beat fixed input mixes with private output transforms across all four aggregates.

\subsection{H20 Prefill Speed and Practical Costs}\label{sec:eval-speed}

\begin{figure*}[t]
\centering
\includegraphics{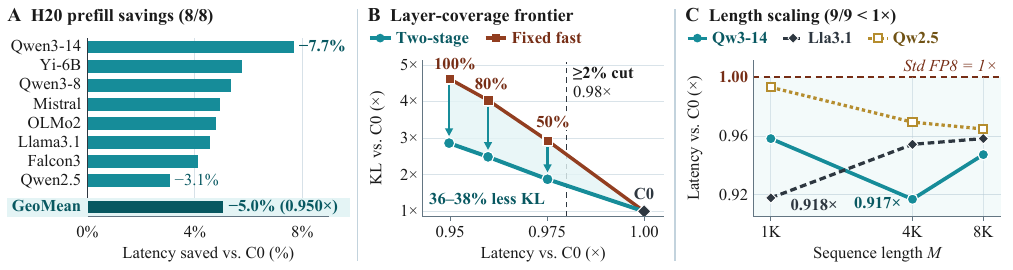}
\caption{Fair H20 batch-1 prefill speed vs.\ producer-fused standard FP8 (C0). (A)~Eight-model latency ($M = 4{,}096$, two GPUs). (B)~Layer-coverage frontier (50--100\%, 64 books). (C)~Sequence-length scaling ($M \in \{1{,}024, 4{,}096, 8{,}192\}$).}
\label{fig:h20-speed}
\end{figure*}

We benchmark batch-1 prefill at sequence length $M = 4{,}096$ on isolated NVIDIA H20 GPUs against a symmetrically producer-fused, concatenated standard FP8 baseline that beats unfused standard FP8 on every model.
Our deployment speeds up all eight models on both GPUs, cutting geometric-mean latency by \ptpctsave{0.9496} to \ptthree{0.9496}$\times$ (Figure~\ref{fig:h20-speed}A).
Component isolation shows that fixed fast FP8 supplies the arithmetic saving, shared inputs and upstream fusion trim transform overhead, and Stage~1 (\ptthree{0.99981}$\times$ vs.\ fixed fast) and Stage~2 (\ptthree{0.99997}$\times$ vs.\ Stage~1) add negligible cost (Appendix~\ref{app:eval}).

Applying fast FP8 to 50\%--100\% of Transformer layers traces a smooth accuracy--latency frontier against fused standard FP8, lowering latency from \pttwo{0.9751}$\times$ to \pttwo{0.9497}$\times$ (Figure~\ref{fig:h20-speed}B).
At every matched coverage, our gauges cut KL roughly a third below fixed fast FP8 across all eight models.
Across sequence lengths $M \in \{1{,}024, 4{,}096, 8{,}192\}$, our deployment stays faster than fused standard FP8 on all nine tested model--length pairs, consistent with fast multiplication's arithmetic savings on H20 (Figure~\ref{fig:h20-speed}C).

Pre-packing uses \pttwo{1.7500}$\times$ standard FP8 projection memory; offline calibration and solving take 23.0~s on Llama-3.1-8B and 28.1~s on Qwen3-14B in-process (component isolation, H20 ridge specs, and two-level transfer in Appendices~\ref{app:eval}--\ref{app:stress}).
All timings are scoped to H20 batch-1 prefill (measured ridge 76.3~FLOP/B); higher-ridge GPUs motivate fusing recombination into the GEMM epilogue.

\section{Related Work}\label{sec:related}

\paragraph{Fast-matmul numerical stability.}
Equivalent linear formulations behave differently in finite precision, from digital filters \citep{Mullis_1976} to fast matrix multiplication \citep{Bini_1980,Higham_1990,Demmel_2007}.
Prior work bounds whole-matrix error, adds diagonal scaling, and searches or optimizes static criteria over rank-7, rank-48, and alternative-basis schemes \citep{ballard2015improving,Karstadt_2020,turner2021l2minimal,Fawzi_2022,dai2022numerical,vermeylen2023stability,dumas2024strassen,dumas2025non,novikov2025alphaevolve,dumas2026more,schwartz-alt-basis}, alongside stochastic rounding \citep{castro2025error}, narrow-range GEMM \citep{Mary_2025}, and an isotropic FP8 optimum \citep{xie2026fast}.
These overlook token-norm imbalance; we derive a row-level error law, add $L_2$ row scaling, and calibrate each layer's gauge.

\paragraph{Fast-matmul systems and quantized transforms.}
Fast-matmul speedups depend on schedules, communication, fusion, planning, and GPU compilers \citep{boyer2009memory,ballard2012communication,benson2014framework,Huang_2016,sidebottom2026fast,Jangda_2026,zhu2026falcongemm}.
Quantization can hurt accuracy: \citet{fernandezmarques2020searching} saw severe INT8 loss in Winograd CNNs and relaxed transforms via retraining.
On Apple Silicon, \citet{andersen2026strassen} fuses normalization/gating into shared fixed sums and peels the BOS row after power-of-two rescaling worsened BF16 perplexity, while \citet{xie2026beyond} address token mixing via exact row-local realizations.
We keep exactness without retraining and share calibrated input mixes across unequal-width GQA in FP8 and block-scaled prefill.

\paragraph{Low-precision and microscaling quantization.}
FP8 accelerates LLM training and prefill \citep{micikevicius2022formats,peng2023training,deepseekai2024deepseek,kurtic2024give,xi2024coat,fishman2024scaling}, while post-training quantization \citep{dettmers2022llm,frantar2023gptq,lin2023awq} and equivalence transforms---scaling \citep{xiao2022smoothquant}, rotations \citep{chee2023quip,tseng2024quip,ashkboos-quarot-2024,lin2024duquant,liu-spinquant-2024}, and affine maps \citep{sun2024flatquant,chen2025wush}---curb outliers before standard GEMMs.
Microscaling shares block scales \citep{dai2021quant,rouhani2023microscaling,nvidia2025pretraining}; recent work studies FP4 clipping and estimation \citep{tseng2025training,castro2025quartet,panferov2026quartet}, wrapped-phase post-round overflow \citep{yu2026mxattention}, tile/global scale coupling \citep{gu2026chalice}, and 1D vs.\ square weight blocks \citep{chen2025tetrajet,egiazarian2025bridging}.
Unlike these operand transforms, our gauges adapt fast-matmul mixing coefficients and pre-round row headroom.

\section{Conclusion}\label{sec:conclusion}

Fast matrix multiplication struggles in low-precision LLMs because mixing unequal-norm token rows exposes smaller rows to large rounding errors hidden by whole-matrix bounds.
We resolve this mismatch while keeping multiplication savings by choosing each layer's gauge, pairing online per-row normalization with offline block-mixing calibration.
Fusing row scaling upstream and sharing calibrated input mixes preserve H20 prefill speedups, while simple scaling and block-layout choices extend the method to emulated block-scaled formats.
Together, this turns algebraic equivalence from a numerical hazard into a lever that lowers rounding error while keeping fast multiplication's speed.

\bibliographystyle{icml2027}
\bibliography{main}

\newpage
\appendix
\onecolumn

\section{Notation, Modeling Assumptions, and Proofs for Section~\ref{sec:law}}\label{app:proofs}

This appendix states the rounding-noise and block-energy assumptions behind \S\ref{sec:law} and proves Theorem~\ref{thm:law} and Proposition~\ref{prop:minmax}.

\subsection{Notation and Modeling Assumptions}\label{app:proofs-assumptions}

Recall the one-level $2 \times 2$ blocking of \S\ref{sec:law-setup}: activations $A \in \mathbb{R}^{M \times K}$ and weights $B \in \mathbb{R}^{K \times N}$ split into half-size blocks $A_{i,k} \in \mathbb{R}^{m_b \times k_b}$ and $B_{k,j} \in \mathbb{R}^{k_b \times n_b}$ with $m_b = M/2$, $k_b = K/2$, $n_b = N/2$, and block indices $i, j, k \in \{0, 1\}$.
An exact rank-7 scheme $(U_r, V_r, W_r)_{r=1}^{7}$ computes seven mixed operands $\tilde{A}_r = \sum_{i,k} (U_r)_{i,k} A_{i,k}$ and $\tilde{B}_r = \sum_{k,j} (V_r)_{k,j} B_{k,j}$ and recombines their products as $C_{i,j} = \sum_{r=1}^{7} (W_r)_{i,j} \tilde{A}_r \tilde{B}_r$.
Let $m \in \{1, \dots, m_b\}$ index each token pair, linking global activation rows $m$ and $m + m_b$.
We write $a_{0,m} = \|a_m\|_2^2$ and $a_{1,m} = \|a_{m+m_b}\|_2^2$ for their squared $L_2$ row energies, $d_{0,m} = d_m > 0$ and $d_{1,m} = d_{m+m_b} > 0$ for their row scales, and $\beta_{k,j} = \|B_{k,j}\|_F^2$ for each weight block's squared Frobenius norm.
To summarize how rank~$r$ weights the two block rows, we define the row masses
\begin{equation}\label{eq:masses}
\mu_{r,i} = \sum_{k \in \{0,1\}} (U_r)_{i,k}^2, \qquad
\omega_{r,i} = \sum_{j \in \{0,1\}} (W_r)_{i,j}^2, \qquad i \in \{0,1\},
\end{equation}
so that $\mu_{r,0} + \mu_{r,1} = \|U_r\|_F^2$ and $\omega_{r,0} + \omega_{r,1} = \|W_r\|_F^2$.
Throughout, $\gamma$ denotes the norm exponent in $d_m \propto \|a_m\|_2^{\gamma}$ ($\gamma = 1$ for $L_2$ scaling, $\gamma = 1/2$ for square-root scaling), while $\alpha = 0.75$ in $d_m = \|a_m\|_2 / \alpha$ is a headroom divisor.

To derive closed-form expected errors for both fast and standard FP8 \citep{Higham_2002}, we analyze fixed operands $(A, B)$ under two idealized assumptions and test the resulting predictions directly under deterministic Hopper FP8 rounding in \S\ref{sec:law-scaling}.
First, the \emph{relative rounding-noise model} represents quantization of each encoded operand row $x \in \mathbb{R}^{k_b}$ (for $\tilde{A}_r$ or stored rows of $\tilde{B}_r^\top$) as an additive perturbation $\Delta x$ satisfying:
\begin{itemize}
\item[(N1)] \emph{Per-coordinate relative variance:} conditioned on $(A, B)$, each coordinate of $\Delta x$ has variance $\eta \|x\|_2^2 / k_b$ for a format constant $\eta > 0$ (for uniform-step rounding with relative half-width $\varepsilon$, $\eta = \varepsilon^2 / 3$).
\item[(N2)] \emph{Conditional zero mean:} $\mathbb{E}[\Delta x \mid A, B] = 0$.
\item[(N3)] \emph{Uncorrelated perturbations:} conditioned on $(A, B)$, rounding errors are uncorrelated across coordinates, between activations and weights, and across distinct block products (the seven fast products or eight standard block products).
\item[(N4)] \emph{Leading-order truncation:} second-order error products $\Delta \tilde{A}_r \Delta \tilde{B}_r$ are dropped.
\end{itemize}
We treat (N1)--(N4) as an analytical baseline for expected second moments.

Second, writing the row-scaled encoded activation as $\tilde{A}_r[m,:] = \sum_{i,k} (U_r)_{i,k} A_{i,k}[m,:] / d_{i,m}$, we obtain closed-form constants for fixed, scaled operands under three \emph{block-energy hypotheses}:
\begin{itemize}
\item[(A1)] \emph{Balanced inner-dimension split:} positive-norm rows split energy evenly across the two halves of $K$, $\|A_{i,k}[m,:]\|_2^2 = a_{i,m}/2$.
\item[(A2)] \emph{Orthogonal block mixing:} mixed block energies satisfy exact sum-of-squares identities,
\[
\|\tilde{A}_r[m,:]\|_2^2 = \sum_{i,k} (U_r)_{i,k}^2 \frac{\|A_{i,k}[m,:]\|_2^2}{d_{i,m}^2}, \qquad
\|\tilde{B}_r\|_F^2 = \sum_{k,j} (V_r)_{k,j}^2 \beta_{k,j}.
\]
\item[(A3)] \emph{Equal weight-block energy:} all four weight blocks share energy $\beta_{k,j} = \beta > 0$, for rows with positive activation and output energy ($a_{i,m} > 0$, $\|C_{i,m}\|_2^2 > 0$).
\end{itemize}
Notice that Theorem~\ref{thm:law} evaluates the pair average of per-row fast-to-standard ratios $\bar{\rho}_m$ (minimized at $q_m = 1$ when $X_0 = X_1 > 0$). By contrast, averaging raw output-relative squared errors $\mathbb{E}\|\Delta C_{i,m}\|_2^2 / \|C_{i,m}\|_2^2$ gives $\frac{2\eta\beta}{k_b}(w_0\rho_m + w_1\rho_{m+m_b})$ with $w_i = a_{i,m}/\|C_{i,m}\|_2^2$, which is proportional to $\bar{\rho}_m$ when $w_0 = w_1$ and in general is minimized at $q_m^\star = \sqrt{(w_0 X_0)/(w_1 X_1)}$ (reducing to $\sqrt{w_0/w_1}$ when $X_0 = X_1 > 0$).

\subsection{Proof of Theorem~\ref{thm:law}}\label{app:proof-thm1}

We prove Theorem~\ref{thm:law} in four steps.
First, Lemma~\ref{lem:row-mse} computes the per-row expected squared error of both fast and standard FP8 under (N1)--(N4) and shows that standard FP8 is invariant to per-row scaling.
Second, taking their ratio under (A1)--(A3) gives the general per-block-row law of Part~(i).
Third, substituting the exact algebraic masses of the balanced base scheme yields the two-constant law of Part~(ii).
Finally, summing absolute squared errors over each pair proves whole-matrix blindness in Part~(iii).

\begin{lemma}[Per-row expected squared error and standard-FP8 scale invariance]\label{lem:row-mse}
Fix $(A, B)$ and divide each input row $(i, m)$ of $A$ by a positive scale $d_{i,m}$ before mixing, forming $\tilde{A}_r[m,:] = \sum_{i',k} (U_r)_{i',k} A_{i',k}[m,:] / d_{i',m}$, then multiply output row $(i, m)$ by $d_{i,m}$ afterward.
Under (N1)--(N4), the conditional expected squared output errors of fast and standard FP8 on row $(i, m)$ are
\begin{equation}\label{eq:row-mse}
\mathbb{E}\bigl[\|\Delta C_{i,m}\|_2^2 \mid A, B\bigr] = \frac{2\eta d_{i,m}^2}{k_b} \sum_{r=1}^{7} \omega_{r,i} \|\tilde{A}_r[m,:]\|_2^2 \|\tilde{B}_r\|_F^2,
\qquad
\mathbb{E}\bigl[\|\Delta C_{i,m}^{\mathrm{std}}\|_2^2 \mid A, B\bigr] = \frac{2\eta}{k_b} \sum_{k,j \in \{0,1\}} \|A_{i,k}[m,:]\|_2^2 \beta_{k,j}.
\end{equation}
In particular, $\mathbb{E}[\|\Delta C_{i,m}^{\mathrm{std}}\|_2^2 \mid A, B]$ is invariant to $d_{i,m}$, and under (A1) and (A3) simplifies to $4\eta \beta a_{i,m} / k_b$.
\end{lemma}

\begin{proof}
For a single encoded block product $\tilde{P}_r = \tilde{A}_r \tilde{B}_r$, dropping the second-order term by (N4) leaves the row-$m$ perturbation $\Delta \tilde{P}_r[m,:] = \Delta \tilde{A}_r[m,:] \tilde{B}_r + \tilde{A}_r[m,:] \Delta \tilde{B}_r$.
By (N2) and (N3), cross terms between the two summands and across coordinates vanish conditionally given $(A, B)$.
Using (N1) coordinate by coordinate, the activation term contributes $\frac{\eta}{k_b}\|\tilde{A}_r[m,:]\|_2^2 \|\tilde{B}_r\|_F^2$.
For the weight term, each column $\ell \in \{1, \dots, n_b\}$ of $\tilde{B}_r$ has per-coordinate variance $\frac{\eta}{k_b}\|\tilde{B}_r[:,\ell]\|_2^2$; contracting with $\tilde{A}_r[m,:]$ and summing over all $n_b$ columns yields $\sum_{\ell=1}^{n_b} \|\tilde{A}_r[m,:]\|_2^2 \cdot \frac{\eta}{k_b}\|\tilde{B}_r[:,\ell]\|_2^2 = \frac{\eta}{k_b}\|\tilde{A}_r[m,:]\|_2^2 \|\tilde{B}_r\|_F^2$.
Summing both contributions gives $\frac{2\eta}{k_b}\|\tilde{A}_r[m,:]\|_2^2 \|\tilde{B}_r\|_F^2$.
Recombining block row $i$ across output halves $j \in \{0, 1\}$ multiplies $\Delta \tilde{P}_r[m,:]$ by $(W_r)_{i,j}$ and sums over $r$.
By (N3), errors from distinct products are uncorrelated, so squaring and summing over $j$ produces the weight $\sum_j (W_r)_{i,j}^2 = \omega_{r,i}$.
Restoring $d_{i,m}$ on output row $(i, m)$ multiplies squared error by $d_{i,m}^2$, proving the fast expression in~\eqref{eq:row-mse}.

Standard $2 \times 2$ blocked multiplication follows the exact same derivation with eight unmixed rank-1 products indexed by $(i, k, j)$ instead of seven mixed products.
Because block row $i$ never mixes with $1 - i$, dividing row $(i, m)$ by $d_{i,m}$ divides $\|A_{i,k}[m,:]\|_2^2$ by $d_{i,m}^2$, which cancels the output factor $d_{i,m}^2$ identically for arbitrary weight-block energies $\beta_{k,j}$.
Under (A1) and (A3), $\sum_{k,j} \|A_{i,k}[m,:]\|_2^2 \beta_{k,j} = 2\beta (a_{i,m}/2 + a_{i,m}/2) = 2\beta a_{i,m}$, yielding $4\eta \beta a_{i,m} / k_b$.
\end{proof}

With Lemma~\ref{lem:row-mse} in hand, Theorem~\ref{thm:law} follows directly.

\begin{proof}[Proof of Theorem~\ref{thm:law}]
\textbf{Part~(i): General per-block-row law.}
Define the own-row and partner-row energy sensitivities for block row $i \in \{0, 1\}$:
\begin{equation}\label{eq:s-x-def}
S_i = \sum_{r=1}^{7} \omega_{r,i} \|V_r\|_F^2 \mu_{r,i}, \qquad
X_i = \sum_{r=1}^{7} \omega_{r,i} \|V_r\|_F^2 \mu_{r,1-i}.
\end{equation}
Notice that $S_i + X_i = \sum_{r=1}^{7} \omega_{r,i} \|V_r\|_F^2 \|U_r\|_F^2$, so summing over both block rows gives $(S_0 + X_0) + (S_1 + X_1) = \Phi$.
Recall from Eq.~\eqref{eq:cpair} the pair's scaled energy ratio $q_m = (a_{0,m}/d_{0,m}^2)/(a_{1,m}/d_{1,m}^2)$.
By (A1)--(A2), $\|\tilde{A}_r[m,:]\|_2^2 = \frac{1}{2}(\mu_{r,0} a_{0,m}/d_{0,m}^2 + \mu_{r,1} a_{1,m}/d_{1,m}^2)$, and by (A2)--(A3), $\|\tilde{B}_r\|_F^2 = \beta \|V_r\|_F^2$.
Substituting both into Lemma~\ref{lem:row-mse} gives, for block row $i = 0$ (global row $m$),
\begin{equation}\label{eq:abs-row0}
\mathbb{E}\bigl[\|\Delta C_{0,m}\|_2^2 \mid A, B\bigr]
= \frac{\eta \beta}{k_b}\left(S_0 a_{0,m} + X_0 a_{1,m}\frac{d_{0,m}^2}{d_{1,m}^2}\right)
= \frac{\eta \beta a_{0,m}}{k_b}\left(S_0 + X_0 q_m^{-1}\right).
\end{equation}
Dividing~\eqref{eq:abs-row0} by the standard-FP8 error $4\eta\beta a_{0,m}/k_b$ from Lemma~\ref{lem:row-mse} cancels $\eta\beta a_{0,m}/k_b$, giving $\rho_m = (S_0 + X_0 q_m^{-1})/4$ (which coincides with the row-relative ratio since $\|C_{0,m}\|_2^2 > 0$ cancels).
Swapping $i = 0$ and $i = 1$ replaces $q_m^{-1}$ with $q_m$, yielding $\rho_{m+m_b} = (S_1 + X_1 q_m)/4$.

\textbf{Part~(ii): Balanced two-constant law.}
Averaging the two rows of pair~$m$ gives $\bar{\rho}_m = (S_0 + S_1 + X_0 q_m^{-1} + X_1 q_m)/8$.
Whenever $X_0 = X_1 = X$, writing $S_0 + S_1 = \Phi - 2X$ and $c_{\mathrm{pair}}(m) = (q_m + q_m^{-1})/2$ yields
\[
\bar{\rho}_m = \frac{\Phi - 2X + 2X c_{\mathrm{pair}}(m)}{8} = \frac{\Phi}{8} + \frac{X}{4}\bigl(c_{\mathrm{pair}}(m) - 1\bigr).
\]
Notice that only $X_0 = X_1$ is required for this two-constant form; when calibrated Stage-2 gauges stretch beyond $\kappa_{\max} = 1$, cross masses generally differ ($X_0 \neq X_1$) and Part~(i) governs instead.

For the balanced base representative of \citet{dumas2024strassen}, an exact closed-form realization in $\mathbb{Q}(\sqrt{3})$ applies $(P, Q, R) = (T_{\mathrm{bal}}, T_{\mathrm{bal}}^{-1}, T_{\mathrm{bal}}^{-1})$ to Strassen's base tensor using the symmetric stretch
\[
T_{\mathrm{bal}} = (1 - t^2)^{-1/2} \begin{pmatrix} 1 & t \\ t & 1 \end{pmatrix},
\qquad t = 2 - \sqrt{3} = \tan(\pi/12).
\]
Rank $r = 1$ is the identity term with $\|U_1\|_F^2 = \|V_1\|_F^2 = \|W_1\|_F^2 = 2$ and $\mu_{1,i} = \omega_{1,i} = 1$.
Each remaining rank $r \in \{2, \dots, 7\}$ has squared Frobenius norm $\|U_r\|_F^2 = \|V_r\|_F^2 = \|W_r\|_F^2 = 4/3$, giving $\Phi_{\mathrm{iso}} = 2^3 + 6(4/3)^3 = 200/9$ and $\Phi_{\mathrm{iso}}/8 = 25/9$.
Writing the three distinct row masses as $a = (2 - \sqrt{3})/3$, $c = 2/3$, and $b = (2 + \sqrt{3})/3$ (which satisfy $a + b = 4/3$ and $ab = 1/9$), direct evaluation of $(U_r, W_r)$ across $r = 2, \dots, 7$ yields the following row-mass pairs (with $i = 1$ reversing $a \leftrightarrow b$):
\[
\begin{array}{c|cccccc}
r & 2 & 3 & 4 & 5 & 6 & 7 \\
\hline
(\mu_{r,0},\, \omega_{r,0}) & (a, a) & (b, c) & (a, c) & (b, b) & (c, a) & (c, b) \\
(\mu_{r,1},\, \omega_{r,1}) & (b, b) & (a, c) & (b, c) & (a, a) & (c, b) & (c, a)
\end{array}
\]
For example, rank $r = 2$ satisfies $\omega_{2,0}\mu_{2,1} = ab$ and $\omega_{2,1}\mu_{2,0} = ba$.
Summing Eq.~\eqref{eq:s-x-def} across all seven ranks cancels $\sqrt{3}$ identically through $ab = 1/9$:
\[
X_0 = X_1 = 2 + \frac{4}{3}\bigl(2ab + 2c(a+b)\bigr) = 2 + \frac{4}{3}\!\left(\frac{2}{9} + \frac{16}{9}\right) = \frac{14}{3}.
\]
The two block rows have equal total sensitivity by symmetry, so $S_i + X_i = \Phi_{\mathrm{iso}}/2 = 100/9$, which gives $S_0 = S_1 = 100/9 - 14/3 = 58/9$.
Hence $\Phi_{\mathrm{iso}}/8 = 25/9$ and $X/4 = 7/6$, establishing Eq.~\eqref{eq:law-bal}.

\textbf{Part~(iii): Whole-matrix blindness.}
Adding Eq.~\eqref{eq:abs-row0} and its partner row gives the pair's summed expected squared error:
\begin{equation}\label{eq:pair-frob}
\mathbb{E}\bigl[\|\Delta C_{0,m}\|_2^2 + \|\Delta C_{1,m}\|_2^2 \mid A, B\bigr]
= \frac{\eta\beta}{k_b}\left[S_0 a_{0,m} + S_1 a_{1,m} + X_0 a_{1,m}\frac{d_{0,m}^2}{d_{1,m}^2} + X_1 a_{0,m}\frac{d_{1,m}^2}{d_{0,m}^2}\right].
\end{equation}
When $S_0 = S_1 = S$ and $X_0 = X_1 = X$, setting either $d_{0,m} = d_{1,m}$ (no scaling) or $d_{0,m}^2 / d_{1,m}^2 = a_{0,m} / a_{1,m}$ (equalized energies, $q_m = 1$) reduces~\eqref{eq:pair-frob} to $\frac{\eta\beta}{k_b}(S + X)(a_{0,m} + a_{1,m})$.
In both regimes—the two readouts used in practice—the pair's contribution to expected squared Frobenius error depends solely on total pair energy $a_{0,m} + a_{1,m}$ and is independent of the raw pair energy ratio $a_{0,m}/a_{1,m}$ (and hence of unscaled mismatch).
\end{proof}

\paragraph{Synthetic sweep control.}
In the Figure~\ref{fig:law}A synthetic experiment across $c_{\mathrm{pair}} \in [1, 288]$ at $d_m = 1$, the fast-to-standard ratio of mean row-relative errors climbs $120.1\times$ (OLS slope $1.15903$, intercept $2.80312$ at $c_{\mathrm{pair}} = 1$, closely matching $7/6$ and $25/9$) while global Frobenius error stays flat ($1.0094\times$ span, slope $\num{-6.631e-05}$).
After applying $L_2$ row scaling, $c_{\mathrm{pair}} \equiv 1$ and the ratio remains flat near $25/9$.

\subsection{Proof of Proposition~\ref{prop:minmax} and Why Row Scaling Stays Pair-Independent}\label{app:proof-prop1}

We now compare power-law scales $d_{i,m} \propto a_{i,m}^{\gamma/2}$ ($= \|a_m\|_2^{\gamma}$ for $i = 0$ and $\|a_{m+m_b}\|_2^{\gamma}$ for $i = 1$) under both the row-relative objective~\eqref{eq:law-bal} and the global squared Frobenius objective~\eqref{eq:pair-frob}.

\begin{proof}[Proof of Proposition~\ref{prop:minmax}]
For any pair with energy ratio $r_e = a_{0,m} / a_{1,m} > 0$, first minimize the global squared Frobenius error~\eqref{eq:pair-frob} over arbitrary positive scale ratios $t = d_{0,m}^2 / d_{1,m}^2$.
For symmetric masses $S_0 = S_1 = S$ and $X_0 = X_1 = X$, the bracket in~\eqref{eq:pair-frob} is $S(a_{0,m} + a_{1,m}) + X(a_{1,m} t + a_{0,m} t^{-1})$.
By AM--GM, $a_{1,m} t + a_{0,m} t^{-1} \ge 2\sqrt{a_{0,m} a_{1,m}}$, giving minimum global expected squared error
\begin{equation}\label{eq:frob-min}
\mathcal{E}_{\mathrm{Frob}}^{\star} = \frac{\eta\beta}{k_b}\Bigl(S(a_{0,m} + a_{1,m}) + 2X\sqrt{a_{0,m} a_{1,m}}\Bigr),
\end{equation}
attained uniquely at $t = \sqrt{a_{0,m}/a_{1,m}}$, i.e., $d_{i,m} \propto a_{i,m}^{1/4}$ ($\gamma = 1/2$).
Meanwhile, a general power-law rule $d_{i,m} \propto a_{i,m}^{\gamma/2}$ yields $q_m = r_e^{1-\gamma}$ and $c_{\mathrm{pair}}(m) = \cosh\bigl((1-\gamma)\ln r_e\bigr)$.

\textbf{Part~(i): Minimax optimality of $\gamma = 1$ among power laws.}
Because $c_{\mathrm{pair}} \ge 1$ with equality iff $q_m = 1$, the row-relative objective $\bar{\rho}_m = (S + X c_{\mathrm{pair}})/4$ has minimum $(S + X)/4 = 25/9$, giving row-relative regret
\[
\mathrm{Reg}_{\mathrm{row}}(\gamma; r_e) = \frac{S + X \cosh\bigl((1-\gamma)\ln r_e\bigr)}{S + X}.
\]
For any $\gamma \neq 1$, $\cosh\bigl((1-\gamma)\ln r_e\bigr) \to \infty$ as $r_e \to \infty$, so $\gamma = 1$ is the unique power law with bounded worst-case row-relative regret (achieving exact regret $1$).
Comparing its global squared error $\frac{\eta\beta}{k_b}(S + X)(a_{0,m} + a_{1,m})$ against~\eqref{eq:frob-min} gives
\[
\mathrm{Reg}_{\mathrm{Frob}}(\gamma = 1; r_e) = \frac{(S + X)(a_{0,m} + a_{1,m})}{S(a_{0,m} + a_{1,m}) + 2X\sqrt{a_{0,m} a_{1,m}}} < \frac{S + X}{S} = \frac{100/9}{58/9} = \frac{50}{29} \approx 1.7241,
\]
with the upper bound $50/29$ approached sharply as $r_e \to 0$ or $r_e \to \infty$.

\textbf{Part~(ii): Global-Frobenius optimality of $\gamma = 1/2$ and unbounded row regret.}
From~\eqref{eq:frob-min}, $\gamma = 1/2$ uniquely minimizes expected squared Frobenius error across unequal-energy pairs.
Under the row-relative metric, however, $\gamma = 1/2$ leaves $q_m = r_e^{1/2}$ and incurs regret $\bigl(S + X\cosh(\tfrac{1}{2}\ln r_e)\bigr)/(S + X)$, which diverges as $r_e \to \infty$.
\end{proof}

\paragraph{Why Stage~1 stays pair-independent.}
If a scaling rule were allowed to inspect both rows $(m, m + m_b)$ simultaneously, setting $h = \frac{1}{2}\ln(a_{0,m}/a_{1,m})$ and clipping $\ln q_m = \mathrm{clip}(h, -L, L)$ with $L = \ln(1 + \sqrt{100/29}) \approx 1.050$ (solving $(e^L - 1)^2 = 2(S + X)/S = 100/29$) would equate the two worst-case regrets at a sharp minimax value of $1.253$.
In Transformer prefill, however, a partner-dependent scale couples token $m$ with token $m + m_b$ at both input mixing and output scale restoration, requiring cross-row norm communication or extra partner-scale buffers instead of single-pass fusion into RMSNorm/SwiGLU and row-local output scaling (\S\ref{sec:compile-shared}).
Within row-independent power laws, $\gamma = 1$ is therefore the unique safe choice.

\section{Calibration Solver, Shared Compilation, and Implementation Validation}\label{app:compile}

Having proved the row-level theory behind Stage~1, we next detail the Stage-2 offline solver and shared-input acceptance rule from \S\ref{sec:compile}, followed by the exactness, bitwise reuse parity, and runtime liveness checks verifying the compiled runtime.

\subsection{Bounded Polar Parameterization, Group Gate, and Scale-Invariant Normalization}\label{app:compile-solver}

Recall Eq.~\eqref{eq:gauge-action}: any invertible $2 \times 2$ triple $(P, Q, R)$ transforms $(U_r^0, V_r^0, W_r^0)$ into an algebraically exact scheme $\mbox{$U_r = P U_r^0 Q^\top$}$, $\mbox{$V_r = Q^{-\top} V_r^0 R^\top$}$, $\mbox{$W_r = P^{-\top} W_r^0 R^{-1}$}$.
To cap the condition number $\kappa_{\max}$ without constrained matrix inversion, we parameterize each factor in $\mathrm{SL}(2)$ using a polar chart with three scalars $(\theta, s, \phi)$:
\[
M(\theta, s, \phi) = R(\theta)\,\mathrm{diag}(e^{s}, e^{-s})\,R(\phi),
\qquad |s| \le s_{\max} = \tfrac{1}{2}\ln\kappa_{\max},
\]
where $R(\cdot)$ is a $2 \times 2$ planar rotation.
This chart supplies an exact inverse $M^{-1} = R(\phi)^\top \mathrm{diag}(e^{-s}, e^{s}) R(\theta)^\top$ and enforces $\kappa_2(M) = e^{2|s|} \le \kappa_{\max}$ automatically (at $\kappa_{\max} = 1$, $s = 0$ and each factor spans rotations in $\mathrm{SO}(2)$).
Across all deployed runs we set $\kappa_{\max} = 1.5$ and add a stretch penalty $\lambda = 10^{-3}$ on $s_P^2 + s_Q^2 + \frac{1}{|\mathcal{G}|}\sum_{p \in \mathcal{G}} s_{R_p}^2$.

\paragraph{Co-input group optimization and $1.02\times$ acceptance rule.}
On four calibration prompts, we collect trace-normalized $4 \times 4$ block inner-product matrices $(G_{A,p}, G_{B,p})$ per projection $p$—where $(G_{A,p})_{(i,k),(i',k')} \propto \langle A_{i,k}/D_i, A_{i',k'}/D_{i'}\rangle_F$ averages row-normalized activation block inner products across calibration prompts and $(G_{B,p})_{(k,j),(k',j')} \propto \langle B_{p,k,j}, B_{p,k',j'}\rangle_F$ records weight-block inner products—and define the relative proxy score $f_p(U, V_p, W_p) = \hat{\Phi}_p(U, V_p, W_p) / \hat{\Phi}_p(U^0, V^0, W^0)$.
For each co-input group $\mathcal{G}$ (three projections for query/key/value, two for gate/up, or one for attention output and MLP down), calibration proceeds in three steps using bounded L-BFGS-B \citep{Byrd_1995} from six starts (identity plus five random starts, up to $150$ iterations each):
\begin{enumerate}
\item \emph{Joint fit:} minimize the regularized group objective $\frac{1}{|\mathcal{G}|}\sum_{p \in \mathcal{G}} f_p + \text{penalty}$ over shared $(P, Q)$ and private $\{R_p\}_{p \in \mathcal{G}}$.
\item \emph{Fixed-$U^0$ fallback baseline (multi-projection groups only):} hold $U = U^0$ and fit each member's private $R_p$ independently, retaining $R_p$ only when it lowers $f_p$ by at least $1.02\times$.
\item \emph{Acceptance gate:} a multi-projection group adopts the joint fit iff it beats both $1$ and the fixed-$U^0$ baseline by at least $1.02\times$ on \emph{both} the unpenalized group mean and the regularized objective; otherwise it falls back to raw $U^0$ with those accepted private $R_p$. Singletons adopt their fit iff $f_p$ improves by at least $1.02\times$ over the base scheme.
\end{enumerate}

In per-projection proxy validation on four held-out validation books ($1{,}820$ total projection units across all eight models), $533$ units remain at Stage~1 (exact $(1, 1)$ ties) and $\num[group-digits=integer,group-separator={,}]{1287}$ receive active Stage-2 gauges.
Predicted proxy drops strongly rank realized Hopper FP8 layer gains, with Spearman $\rho = 0.7359$ (95\% CI $[0.6272, 0.7943]$) on the $\num[group-digits=integer,group-separator={,}]{1287}$ conditioned units and $\rho = 0.860$ ($[0.807, 0.902]$) across all $1{,}820$ units.
All end-to-end accuracy and latency evaluations include fallback layers.

\paragraph{Why rank-wise normalization keeps $U$ shared across widths.}
In Eq.~\eqref{eq:gauge-action}, $U_r = P U_r^0 Q^\top$ acts solely on the $2 \times 2$ block index and never touches output width $N_p$.
Standard three-way norm balancing would divide $U_r$ by a function of $\|V_{p,r}\|_F$ and $\|W_{p,r}\|_F$, breaking sharing across group members.
For multi-projection groups, we therefore write $\nu_{u,r} = \|U_r\|_F$, $\nu_{v,p,r} = \|V_{p,r}\|_F$, and $\nu_{w,p,r} = \|W_{p,r}\|_F$, normalize $U_r \mapsto U_r / \nu_{u,r}$, and rebalance the private pair via
\[
V_{p,r} \mapsto \sqrt{\frac{\nu_{u,r}\nu_{w,p,r}}{\nu_{v,p,r}}}\, V_{p,r}, \qquad
W_{p,r} \mapsto \sqrt{\frac{\nu_{u,r}\nu_{v,p,r}}{\nu_{w,p,r}}}\, W_{p,r}.
\]
Because the product of the three rank-wise multipliers is $1$, both the exact bilinear tensor and the quadratic objective $\hat{\Phi}_p$ (Eq.~\eqref{eq:proxy}) remain invariant while $U$ stays bit-identical across unequal-width projections such as grouped-query attention (singletons retain standard per-projection balancing or the raw base fallback).
Within one compiled fit, reusing this shared FP8 activation encoding is bit-exact whenever members share identical input bits, row order, padding, blocking, and scale policy.

\subsection{Exactness and Runtime Verification}\label{app:compile-validation}

We verify both the algebraic construction and the compiled runtime before benchmarking.
Across 96 compiled (group, width) configurations, the normalized shared factors $U$ are bit-identical and the worst-case FP64 tensor reconstruction error is $\num{2.31e-14}$.
In GPU execution, the shared-input path matches an independent non-reusing reference bit-for-bit across all 288/288 full-logit parity checks (including odd sequence lengths), fused upstream scale producers match standalone kernels bit-for-bit across 160/160 shape configurations, and live buffer-liveness fault injections confirm active runtime guards against stale buffer reuse.
Finally, the learned and base activation-quantization kernels match independent FP64/CPU references (1.0000 FP8 code match), and the deployed emulated block-scaled quantizers match CPU references within $3.18 \times 10^{-9}$ relative error; in post-norm OLMo2-7B, layer~0 precedes normalization and adds one standalone scale pass (Table~\ref{tab:app-models}).

\clearpage
\section{Block-Scaled Format Derivations and Multi-Format Grid}\label{app:formats}

Section~\ref{sec:formats} summarized two practical interactions between two-stage gauges and block-scaled formats—power-of-two clipping and weight-tile coupling—yielding two simple defaults ($\alpha = 0.75$ and native $1 \times B$ weight blocks).
We now give the closed-form derivations, controlled counterfactuals, and multi-format proxy grid behind those conclusions.

\subsection{Power-of-Two Clipping Thresholds, Octave Periodicity, and Counterfactual Checks}\label{app:formats-clip}

Under the OCP microscaling convention \citep{rouhani2023microscaling}, away from exponent clamps and zero floors, a block with positive maximum $m_{\max} > 0$ receives power-of-two scale $s = 2^{\lfloor \log_2 m_{\max} \rfloor - \mathrm{off}}$, where $\mathrm{off} = 8$ for MXFP8 (E4M3, ceiling $q_{\max} = 448$) and $\mathrm{off} = 2$ for MXFP4 (E2M1, $q_{\max} = 6$).
Writing $\phi = \mathrm{frac}(\log_2 m_{\max}) \in [0, 1)$, the scaled maximum is $q = m_{\max} / s = 2^{\mathrm{off} + \phi} \in [2^{\mathrm{off}}, 2^{\mathrm{off}+1})$.
Pre-round range exceedance ($q > q_{\max}$) therefore occurs iff
\begin{equation}\label{eq:clip-zone}
\phi > \log_2\!\left(\frac{q_{\max}}{2^{\mathrm{off}}}\right)
= \begin{cases}
\log_2(7/4) \approx 0.80735 & \text{(MXFP8, uniform phase-interval length } \log_2(8/7) \approx 19.26\%\text{)}, \\
\log_2(3/2) \approx 0.58496 & \text{(MXFP4, uniform phase-interval length } \log_2(4/3) \approx 41.50\%\text{)}.
\end{cases}
\end{equation}
We distinguish this \emph{pre-round range exceedance} ($m_{\max}/s > q_{\max}$) from post-round overflow, which depends on nearest-rounding ties \citep{yu2026mxattention}.
By contrast, ceiling power-of-two scaling $s = 2^{\lceil \log_2(m_{\max}/q_{\max}) \rceil}$ satisfies $q \le q_{\max}$ in exact arithmetic ($0\%$ exceedance).

Because Stage~1 divides every row by $d_m = \|a_m\|_2 / \alpha$, doubling $\alpha \mapsto 2\alpha$ multiplies every block maximum by $2$ and shifts $\lfloor \log_2 m_{\max} \rfloor$ by $+1$.
In an ideal unclamped power-of-two quantizer, normalized codes stay identical while dequantized activations double and cancel when output scales $d_m$ are restored, so $\alpha$ enters solely through its octave phase $\mathrm{frac}(\log_2 \alpha)$.

\paragraph{Counterfactual verification.}
Clip frequency alone does not predict the KL penalty.
Across transformed-activation blocks on eight validation books, combining Eq.~\eqref{eq:clip-zone} with the empirical block-maximum phase distribution reproduces measured block-clip fractions to four decimals on both Llama-3.1-8B (Table~\ref{tab:app-c1-c2}) and Mistral-7B ($0.2016$ at $\alpha = 0.75$ vs.\ $0.1849$ at $\alpha = 1$).
Yet on Llama-3.1-8B, $\alpha = 1$ clips \emph{fewer} blocks than $\alpha = 0.75$ while producing noticeably worse opening-window KL, whereas $\alpha = 1.5$ agrees closely with $\alpha = 0.75$ ($0.08712$ vs.\ $0.08709$) as octave periodicity predicts (Table~\ref{tab:app-c1-c2}, left).
Restoring only the clipped elements at $\alpha = 1$ removes the KL spike, whereas restoring equally many largest unclipped elements (a count-matched sham) fails to help.
Mistral-7B exhibits the same unclip-versus-sham separation (Figure~\ref{fig:formats}A), supporting $\alpha = 0.75$ as our empirical default.

\begin{table}[!htbp]
\centering
\caption{Left: OCP MXFP8 clipping counterfactual on Llama-3.1-8B (8 validation books, BOS KL, fixed fast + Stage~1; $\alpha = 1.5$ KL is 0.08712). Right: Mistral-7B \texttt{L0\_v\_proj} isolated intervention on 32 fresh books (BOS KL ratio vs.\ Stage~1; $< 1$ improves over Stage~1).}
\label{tab:app-c1-c2}
\footnotesize
\renewcommand{\arraystretch}{1.12}
\setlength{\tabcolsep}{4pt}
\begin{tabularx}{\textwidth}{lcccc @{\hspace{16pt}} Xcc}
\toprule
\multicolumn{5}{c}{\textbf{OCP MXFP8 Clipping Counterfactual (Llama-3.1-8B)}} & \multicolumn{3}{c}{\textbf{Mistral-7B \texttt{L0\_v\_proj} (NVFP4 vs.\ Stage~1)}} \\
\cmidrule(r){1-5}\cmidrule(l){6-8}
\textbf{$\alpha$} & \textbf{Clip Frac.} & \textbf{Original KL} & \textbf{Unclip Only} & \textbf{Matched Sham} & \textbf{Weight Layout} & \textbf{Free $g$} & \textbf{Fixed $g$} \\
\midrule
0.75 & 0.2028 & 0.08709 & 0.07680 & --- & Square $16 \times 16$ & 1.6043 & 1.2084 \\
1.00 & 0.1839 & 0.11727 & 0.07319 & 0.13224 & Native $1 \times 16$ & 0.9732 & 1.0475 \\
\bottomrule
\end{tabularx}
\par\vspace{3pt}\noindent\raggedright
{\footnotesize Left: count-matched sham targets the anomalous $\alpha = 1$ arm (---: not applicable). Right: at fixed $g$, the $1 \times 16$ ratio ($1.0475$) is statistically unresolved (95\% CI crosses $1$).}
\end{table}

\subsection{Weight-Tile Coupling, Mistral Layer-0 Dissection, and Multi-Format Proxy Grid}\label{app:formats-tile}

Along the output axis, Stage~2's weight transform $V_r = Q^{-\top} V_r^0 R^\top$ mixes channel $n$ solely with channel $n + N/2$ (while also mixing input halves $k$ and $k + K/2$).
In stored $[\text{output}, K]$ layout under two-level NVFP4 scaling, let $m_j$ denote the 16-wide absolute maximum of encoded output row $j$, let $T$ be a tile of 16 consecutive rows with $M_T = \max_{j \in T} m_j$, and let $g = \max|\tilde{B}_r| / (6 \cdot 448)$ be the rank-global scale.
Away from exponent clamps and zero floors, each local scale is $f_g(m) = g\,Q_{\mathrm{E4M3}}\!\bigl(m / (6g)\bigr)$.
Under square $16 \times 16$ weight tiles, all 16 rows in $T$ share $f_g(M_T)$, so a large entry injected into one channel can inflate the shared scale for up to 15 neighboring channels.
Under native $1 \times 16$ micro-blocks, each row carries its own local scale $f_g(m_j)$: whenever $g$ is held fixed and neighbor inputs are unchanged, perturbing one row preserves all 15 neighbors' scales and quantized weights identically.
In a constructed fixed-$g$ CPU witness, perturbing one sink row alters $15$ of 15 neighbors under $16 \times 16$ tiles (weight MSE $2.020\times$, output MSE $2.113\times$) versus $0$ neighbors under $1 \times 16$ blocks ($1.000\times$ MSE).
When $g$ is recomputed after a perturbation, however, a shifted global maximum still couples channels in either layout \citep{gu2026chalice}.

\paragraph{Mistral-7B \texttt{L0\_v\_proj} dissection.}
On an eight-book development screen under square NVFP4, inserting only layer~0's value-projection gauge into Stage~1 reproduced $\ptone{\fpeval{0.9896*100}}\%$ of the full Stage-2 opening-window KL regression (reverting it removed $\ptone{\fpeval{0.9143*100}}\%$ of the early-attention gap).
On 32 fresh books, Table~\ref{tab:app-c1-c2} (right) separates global-scale and within-tile effects on \texttt{L0\_v\_proj} alone.
Holding $g$ fixed removes $65.5\%$ of the square-tile excess ($1.6043\times \to 1.2084\times$) while leaving $+20.8\%$ residual within-tile excess relative to Stage~1, showing that both global-scale shifts and within-tile coupling contribute under square tiles; switching to native $1 \times 16$ blocks removes the deployed regression ($0.9732\times$).

\paragraph{Multi-format proxy mechanism grid.}
Table~\ref{tab:app-l2-grid} evaluates offline proxy $\hat{\Phi}$ alignment across matched 1D and square-tile layouts for five scale rules on the $\num[group-digits=integer,group-separator={,}]{1287}$ conditioned projections of all eight models.
Two directional patterns stand out cleanly.
First, under OCP floor clipping (\texttt{E8M0 OCP}), 1D blocks show a small negative 1D$-$2D proxy shift ($-0.0186$ in FP8, $-0.0317$ in FP4), whereas removing clipping via exact-ceiling scaling (\texttt{E8M0 ceil}) restores exact Spearman parity across every tested FP8 layout ($\Delta\rho = +0.0000$).
Second, on unclipped continuous FP8 and native FP4 E4M3 (NVFP4), matched-width 1D blocks improve conditioned proxy alignment over square tiles (by $\num[retain-explicit-plus]{+0.0360}$ and $\num[retain-explicit-plus]{+0.0262}$, respectively).

\begin{table}[!htbp]
\centering
\caption{Conditioned Spearman rank correlation ($\rho$, \num[group-digits=integer,group-separator={,}]{1287} conditioned units across 8 models on 4 validation books) across matched 1D and square-tile ($B^2$) emulated formats. Rightmost column reports matched-width $\rho(1 \times B) - \rho(B \times B)$.}
\label{tab:app-l2-grid}
\footnotesize
\renewcommand{\arraystretch}{1.14}
\setlength{\tabcolsep}{4pt}
\begin{tabularx}{\textwidth}{l X c c c c c}
\toprule
\textbf{Data} & \textbf{Scale Rule} & \textbf{$1 \times 16$} & \textbf{$1 \times 32$} & \textbf{$1 \times 128$} & \textbf{Square Control ($B^2$)} & \textbf{Matched 1D $-$ 2D $\Delta\rho$} \\
\midrule
FP8 (E4M3) & FP32 continuous & 0.7786 & 0.7710 & 0.7663 & 0.7303 ($128^2$) & \num[retain-explicit-plus]{+0.0360} \\
\rowcolor{tblours}\textcolor{tbloursink}{FP8 (E4M3)} & \textcolor{tbloursink}{E8M0 ceil (exact ceiling)} & \textcolor{tbloursink}{0.8090} & \textcolor{tbloursink}{0.8090} & \textcolor{tbloursink}{0.8090} & \textcolor{tbloursink}{0.8090 ($32^2$)} & \textcolor{tbloursink}{\textbf{+0.0000}} \\
FP8 (E4M3) & E8M0 OCP (floor-8) & 0.7285 & 0.7358 & 0.7491 & 0.7544 ($32^2$) & \num{-0.0186} \\
\midrule
\rowcolor{tblours}\textcolor{tbloursink}{FP4 (E2M1)} & \textcolor{tbloursink}{E4M3 local ($1 \times 16$ NVFP4$^\dagger$)} & \textcolor{tbloursink}{0.8723} & \textcolor{tbloursink}{0.8792} & \textcolor{tbloursink}{0.7937} & \textcolor{tbloursink}{0.8460 ($16^2$)} & \textcolor{tbloursink}{\textbf{\num[retain-explicit-plus]{+0.0262}}} \\
FP4 (E2M1) & E8M0 OCP (floor-2) & 0.7351 & 0.7501 & 0.7037 & 0.7668 ($16^2$) & \num{-0.0317} \\
\bottomrule
\end{tabularx}
\par\vspace{3pt}\noindent\raggedright
{\footnotesize $^\dagger$Native NVFP4 uses $1 \times 16$ blocks; $1 \times 32$ and $1 \times 128$ show wider-block E4M3-scale controls.}
\end{table}

\clearpage
\section{Experimental Setup and Extended Empirical Results}\label{app:eval}

This appendix records our shared model suite, dataset splits, hardware setup, and per-model breakdowns across FP8 quality, 5-shot MMLU, emulated microscaling, and H20 prefill latency.

\subsection{Models, Data Splits, Hardware Environment, and Statistical Protocol}\label{app:eval-setup}

Table~\ref{tab:app-models} lists all eight evaluated open-weight checkpoints spanning six architecture families, both pre-norm and post-norm layouts, and unequal-width grouped-query attention.
Full-coverage evaluation wraps 100\% of body linear projections (196--280 per model) in fast FP8 while keeping embeddings, layer norms, attention softmax, and the output head in BF16.

\begin{table}[!htbp]
\centering
\caption{Evaluated open-weight model suite, architectural dimensions, and Stage-1 producer fusion counts.}
\label{tab:app-models}
\footnotesize
\renewcommand{\arraystretch}{1.12}
\setlength{\tabcolsep}{4pt}
\begin{tabularx}{\textwidth}{l >{\raggedright\arraybackslash}X c c c c c c}
\toprule
\textbf{Short Name} & \textbf{Checkpoint} & \textbf{Layers} & \textbf{Hidden $K$} & \textbf{FFN} & \textbf{Norm} & \textbf{Linears} & \textbf{Mixes (Fused / Solo)} \\
\midrule
OLMo2-7B & \texttt{OLMo-2-1124-7B-Instruct} \citep{olmo2024olmo} & 32 & 4,096 & 11,008 & Post & 224 & 128 (95 / 33) \\
Yi-6B & \texttt{Yi-6B} \citep{yi} & 32 & 4,096 & 11,008 & Pre & 224 & 128 (96 / 32) \\
Llama-3.1-8B & \texttt{Llama-3.1-8B-Instruct} \citep{llama3} & 32 & 4,096 & 14,336 & Pre & 224 & 128 (96 / 32) \\
Mistral-7B & \texttt{Mistral-7B-Instruct-v0.3} \citep{jiang2023mistral} & 32 & 4,096 & 14,336 & Pre & 224 & 128 (96 / 32) \\
Falcon3-7B & \texttt{Falcon3-7B-Instruct} \citep{falconllm2024falcon3} & 28 & 3,072 & 23,040 & Pre & 196 & 112 (84 / 28) \\
Qwen2.5-7B & \texttt{Qwen2.5-7B-Instruct} \citep{qwen25} & 28 & 3,584 & 18,944 & Pre & 196 & 112 (84 / 28) \\
Qwen3-8B & \texttt{Qwen3-8B} \citep{yang-qwen3-2025} & 36 & 4,096 & 12,288 & Pre & 252 & 144 (108 / 36) \\
Qwen3-14B & \texttt{Qwen3-14B} \citep{yang-qwen3-2025} & 40 & 5,120 & 17,408 & Pre & 280 & 160 (120 / 40) \\
\bottomrule
\end{tabularx}
\end{table}

\paragraph{Datasets, disjoint splits, and metrics.}
Deployed Stage-2 gauges are calibrated once per model on four PG-19 books and reused without refitting across all held-out evaluations; refitted Stage-2-only ablations use separate calibration fits and never touch evaluation data.
Four disjoint PG-19 books serve as the offline proxy validation panel (\S\ref{sec:compile}, Appendix~\ref{app:formats}).
Primary FP8 quality (\S\ref{sec:eval-acc}) evaluates 128 fresh held-out PG-19 books (four non-overlapping 4,096-token windows per book; simpler scaling baselines and the $\gamma$ exponent sweep use 64 books $\times$ 2 windows), reporting forward whole-window KL divergence $\mathrm{KL}(p_{\mathrm{BF16}} \| p_{\mathrm{quant}})$ (averaged across windows and books within each model, then geometric-meaned across models, from BF16 logits cast to FP32) alongside final next-token KL (the unexposed token immediately beyond the prompt).
In Table~\ref{tab:ablations}, Stage~2 \emph{fixed} evaluates Stage-1-calibrated gauges without Stage~1, \emph{refit} computes $G_A$ and refits Stage~2 on unscaled activations ($D = I$), and SmoothQuant-style channel scaling applies $s_j = \sqrt{\max|X_j| / \max|W_j|}$ per co-input group.
Out-of-domain C4 and WikiText-2 (64 spans each) evaluate zero-refit transfer (where Stage~2 also beats Stage~1 on all eight models: $0.9609\times$ on C4 and $0.9667\times$ on WikiText-2), and 5-shot MMLU (\S\ref{sec:eval-mmlu}) evaluates the $\num[group-digits=integer,group-separator={,}]{12913}$-item eligible complement (disjoint from a 1,024-item development slice) across five representative models from five families on choice accuracy and 4-way gold-option negative log-likelihood (NLL4).

\paragraph{Hardware, timing hygiene, and confidence intervals.}
All real-FP8 experiments run on NVIDIA H20 GPUs (95\,GB HBM3; CUDA 13.0, PyTorch 2.13.0 \citep{paszke2019pytorch}, Triton 3.7.1 \citep{tillet-triton-2019}, \texttt{deep\_gemm} 0.2.0 \citep{deepgemm2025}, TF32 and autocast disabled).
Independent sustained benchmarks on this H20 hardware measure $254.2$~TFLOP/s FP8 throughput and $\num[group-digits=integer,group-minimum-digits=4,group-separator={,}]{3333}$~GB/s HBM bandwidth (ridge point $76.3$~FLOP/B).
Latency runs execute on isolated GPUs at locked clocks without thermal throttling, randomizing arm order via balanced squares across two physical H20 devices.
Primary FP8, MMLU, and H20 timing 95\% confidence intervals use $20{,}000$ clustered bootstrap resamples (clustered by book for PG-19, by item for MMLU, and by balanced square for timing); validation Spearman (clustered by model) and emulated microscaling intervals use $10{,}000$ resamples.

\paragraph{Hopper FP8 causal pairing protocol.}
In the \S\ref{sec:law-scaling} Hopper FP8 pairing test (32 fresh PG-19 books, 15 projections per model across 3 depths and 5 roles; Figure~\ref{fig:law}A plots 360 medians across $8 \times 15 \times 3$ pairings: natural, adjacent, and extreme), all 256 model--book means of net difference-in-differences on mean row-relative squared error are positive, while global squared Frobenius error shows a negative net shift ($-8.89 \times 10^{-6}$).
Because near-zero reference rows in Yi-6B \texttt{L0\_down\_proj} dominate the raw mean (Figure~\ref{fig:law}B), \S\ref{sec:law-scaling} reports the seven-model Yi-excluded mean ($+4.438 \times 10^{-4}$, 95\% CI $[4.308, 4.563] \times 10^{-4}$).

\FloatBarrier
\subsection{Extended FP8 Quality and 5-Shot MMLU}\label{app:eval-quality}

Table~\ref{tab:app-e2} breaks down the 128-book FP8 KL results behind Figure~\ref{fig:quality}A and Table~\ref{tab:ablations}.
Two-stage conditioning improves over fixed fast FP8 on every evaluated model (geometric mean $0.6519\times$, and $0.8068\times$ across the remaining seven models after excluding the largest responder, OLMo2-7B).
On nearly norm-balanced Falcon3-7B, Stage~2 supplies the net improvement over fixed fast ($0.951\times$), while on Yi-6B two-stage beats Stage~1 on 120 of 128 books despite two late-book outlier windows in the arithmetic mean; shared-input calibration stays statistically indistinguishable from per-layer calibration ($1.0127\times$, 95\% CI $[0.9967, 1.0325]$, beating per-layer on five of eight models).

\begin{table}[!htbp]
\centering
\caption{Per-model long-context FP8 KL ratios and absolute mean KL (nats/token) on 128 fresh PG-19 books (four 4,096-token windows per book; $< 1$ favors numerator; Next-Tok = final next-token Ours/Fixed).}
\label{tab:app-e2}
\footnotesize
\renewcommand{\arraystretch}{1.07}
\setlength{\tabcolsep}{2pt}
\begin{tabularx}{\textwidth}{l c Y Y Y Y Y Y Y}
\toprule
\textbf{Model} & \textbf{Std / Ours (nats)} & \textbf{Fixed / Std} & \textbf{Ours / Std} & \textbf{Ours / Fixed} & \textbf{Stage~1 / Fixed} & \textbf{Ours / Stage~1} & \textbf{Ours / Fix-$U^0$+$R^\dagger$} & \textbf{Next-Tok} \\
\midrule
OLMo2-7B & 0.0082\,/\,0.0216 & 17.962 & 2.634 & 0.147 & 0.150 & 0.977 & 0.977 & 0.169 \\
Yi-6B & 0.0059\,/\,0.0160 & 4.088 & 2.717 & 0.665 & 0.648 & 1.026 & 0.989 & 0.641 \\
Llama-3.1-8B & 0.0073\,/\,0.0237 & 4.619 & 3.273 & 0.709 & 0.733 & 0.967 & 0.995 & 0.836 \\
Mistral-7B & 0.0037\,/\,0.0106 & 3.616 & 2.853 & 0.789 & 0.805 & 0.980 & 0.986 & 0.879 \\
Falcon3-7B & 0.0064\,/\,0.0186 & 3.055 & 2.907 & 0.951 & 1.029 & 0.925 & 0.930 & 0.868 \\
Qwen2.5-7B & 0.0057\,/\,0.0144 & 2.747 & 2.541 & 0.925 & 0.955 & 0.969 & 0.979 & 1.036 \\
Qwen3-8B & 0.0075\,/\,0.0256 & 4.109 & 3.441 & 0.838 & 0.880 & 0.952 & 0.955 & 0.892 \\
Qwen3-14B & 0.0053\,/\,0.0169 & 3.906 & 3.174 & 0.813 & 0.867 & 0.937 & 0.952 & 0.674 \\
\midrule
\rowcolor{tblours}\textcolor{tbloursink}{\textbf{GeoMean}} & \textcolor{tbloursink}{\textbf{---}} & \textcolor{tbloursink}{\textbf{4.4900}} & \textcolor{tbloursink}{\textbf{2.9273}} & \textcolor{tbloursink}{\textbf{0.6519}} & \textcolor{tbloursink}{\textbf{0.6747}} & \textcolor{tbloursink}{\textbf{0.9663}} & \textcolor{tbloursink}{\textbf{0.9702}} & \textcolor{tbloursink}{\textbf{0.6750}} \\
\textbf{95\% CI} & --- & {\scriptsize[4.431, 4.551]} & {\scriptsize[2.908, 2.946]} & {\scriptsize[0.6415, 0.6635]} & --- & {\scriptsize[0.9508, 0.9854]} & {\scriptsize[0.9583, 0.9859]} & {\scriptsize[0.6090, 0.7443]} \\
\bottomrule
\end{tabularx}
\par\vspace{3pt}\noindent\raggedright
{\footnotesize $^\dagger$Internal fixed-$U^0$ ($P = Q = I$) ablation with $1.02\times$-gated private $R_p$ on co-input siblings and calibrated singletons. ``---'': not aggregated / secondary ablation without clustered bootstrap CI.}
\end{table}
\FloatBarrier

Table~\ref{tab:app-e6} reports per-model 5-shot MMLU accuracy (including raw BF16 and Stage-1-only baselines) and gold-option likelihood across all $\num[group-digits=integer,group-separator={,}]{12913}$ held-out items ($64{,}565$ total evaluations).
Pooled accuracy stays well within $1.0$~pp of BF16 ($+0.325$~pp, 95\% CI $[+0.156, +0.491]$) and improves over fixed fast FP8 by $+0.327$~pp—with Stage~2 supplying $+0.24$~pp beyond Stage~1 alone (Stage~1: $+0.08$~pp to two decimals) and outperforming Stage~1 on all five models—while gold-option NLL4 recovers on all five models ($\num{-0.0431}$~nats overall).

\begin{table}[!htbp]
\centering
\caption{Per-model 5-shot MMLU raw BF16 / Stage-1 / Two-stage accuracies (\%), accuracy differences (pp; smaller BF16 gap and larger gain over fixed fast are better), and 4-choice gold-option NLL differences (nats; negative is better) across \num[group-digits=integer,group-separator={,}]{12913} held-out items.}
\label{tab:app-e6}
\footnotesize
\renewcommand{\arraystretch}{1.07}
\setlength{\tabcolsep}{2.5pt}
\begin{tabularx}{\textwidth}{l c c c Y Y Y Y Y}
\toprule
\textbf{Model} & \textbf{BF16} & \textbf{Stg.~1} & \textbf{Ours} & \textbf{BF16$-$Ours} & \textbf{BF16$-$Std} & \textbf{Ours$-$Fix} & \textbf{Ours$-$Fix NLL} & \textbf{Ours$-$BF16 NLL} \\
\midrule
OLMo2-7B & 60.43 & 59.96 & 60.24 & \num[retain-explicit-plus]{+0.19} & \num[retain-explicit-plus]{-0.12} & \num[retain-explicit-plus]{-0.12} & \num[retain-explicit-plus]{-0.1429} & \num[retain-explicit-plus]{-0.0050} \\
Yi-6B & 63.35 & 62.82 & 63.11 & \num[retain-explicit-plus]{+0.24} & \num[retain-explicit-plus]{+0.32} & \num[retain-explicit-plus]{+0.31} & \num[retain-explicit-plus]{-0.0043} & \num[retain-explicit-plus]{+0.0080} \\
Llama-3.1-8B & 68.01 & 67.15 & 67.38 & \num[retain-explicit-plus]{+0.63} & \num[retain-explicit-plus]{+0.05} & \num[retain-explicit-plus]{+0.74} & \num[retain-explicit-plus]{-0.0113} & \num[retain-explicit-plus]{+0.0111} \\
Falcon3-7B & 70.33 & 69.88 & 69.95 & \num[retain-explicit-plus]{+0.39} & \num[retain-explicit-plus]{+0.15} & \num[retain-explicit-plus]{+0.14} & \num[retain-explicit-plus]{-0.0173} & \num[retain-explicit-plus]{+0.0020} \\
Qwen3-14B & 78.60 & 78.07 & 78.42 & \num[retain-explicit-plus]{+0.19} & \num[retain-explicit-plus]{+0.05} & \num[retain-explicit-plus]{+0.57} & \num[retain-explicit-plus]{-0.0397} & \num[retain-explicit-plus]{-0.0201} \\
\midrule
\rowcolor{tblours}\textcolor{tbloursink}{\textbf{Pooled}} & \textcolor{tbloursink}{\textbf{68.15}} & \textcolor{tbloursink}{\textbf{67.58}} & \textcolor{tbloursink}{\textbf{67.82}} & \textcolor{tbloursink}{\textbf{+0.325}} & \textcolor{tbloursink}{\textbf{\num[retain-explicit-plus]{+0.090}}} & \textcolor{tbloursink}{\textbf{+0.327}} & \textcolor{tbloursink}{\textbf{\num{-0.0431}}} & \textcolor{tbloursink}{\textbf{\num{-0.0008}}} \\
\textbf{95\% CI} & --- & --- & --- & {\scriptsize[$+0.156$, $+0.491$]} & {\scriptsize[\num[retain-explicit-plus]{-0.042}, \num[retain-explicit-plus]{+0.221}]} & {\scriptsize[$+0.127$, $+0.524$]} & {\scriptsize[\num{-0.0471}, \num{-0.0391}]} & {\scriptsize[\num[retain-explicit-plus]{-0.0033}, \num[retain-explicit-plus]{+0.0018}]} \\
\bottomrule
\end{tabularx}
\end{table}

\FloatBarrier
\subsection{Extended Emulated Microscaling Results}\label{app:eval-formats}

Table~\ref{tab:app-f2} breaks down the 64-book FP32-emulated microscaling results behind Figure~\ref{fig:quality}C, reusing the FP8-calibrated gauges from \S\ref{sec:compile} without refitting.
Both shared and per-layer gauges improve over fixed fast in all 32 model--format--window cells, and shared gauges beat the fixed-$U^0$ private-$R$ baseline across all four format--window aggregates (Table~\ref{tab:app-f2} note).
On Mistral-7B's opening window under NVFP4, switching per-layer gauges from square $16 \times 16$ weight tiles ($1.1378\times$) to native $1 \times 16$ blocks ($0.6785\times$) flips the regression cleanly (paired ratio of ratios $0.5963$, 95\% CI $[0.5453, 0.6526]$).

\begin{table}[!htbp]
\centering
\caption{Per-model FP32-emulated MXFP8 ($1 \times 32$) and NVFP4 ($1 \times 16$) KL ratios relative to unconditioned fixed fast on 64 fresh PG-19 books (opening BOS and middle MID 1,024-token windows; Sh.\ = shared, Per-L.\ = per-layer; $< 1$ favors our gauges).}
\label{tab:app-f2}
\footnotesize
\renewcommand{\arraystretch}{1.01}
\setlength{\tabcolsep}{3pt}
\begin{tabularx}{\textwidth}{l Y Y Y Y Y Y Y Y}
\toprule
& \multicolumn{4}{c}{\textbf{Emulated MXFP8 ($1 \times 32$, OCP)}} & \multicolumn{4}{c}{\textbf{Emulated NVFP4 ($1 \times 16$)}} \\
\cmidrule(lr){2-5}\cmidrule(lr){6-9}
\textbf{Model} & \textbf{BOS Sh.} & \textbf{BOS Per-L.} & \textbf{MID Sh.} & \textbf{MID Per-L.} & \textbf{BOS Sh.} & \textbf{BOS Per-L.} & \textbf{MID Sh.} & \textbf{MID Per-L.} \\
\midrule
OLMo2-7B & 0.130 & 0.134 & 0.119 & 0.118 & 0.366 & 0.360 & 0.343 & 0.339 \\
Yi-6B & 0.474 & 0.494 & 0.606 & 0.604 & 0.639 & 0.559 & 0.463 & 0.446 \\
Llama-3.1-8B & 0.657 & 0.657 & 0.548 & 0.519 & 0.440 & 0.435 & 0.422 & 0.415 \\
Mistral-7B & 0.880 & 0.885 & 0.804 & 0.741 & 0.670 & 0.678 & 0.656 & 0.683 \\
Falcon3-7B & 0.931 & 0.928 & 0.961 & 0.940 & 0.931 & 0.921 & 0.938 & 0.916 \\
Qwen2.5-7B & 0.771 & 0.750 & 0.747 & 0.723 & 0.879 & 0.876 & 0.855 & 0.841 \\
Qwen3-8B & 0.609 & 0.585 & 0.579 & 0.538 & 0.801 & 0.783 & 0.781 & 0.780 \\
Qwen3-14B & 0.738 & 0.748 & 0.747 & 0.716 & 0.680 & 0.693 & 0.669 & 0.672 \\
\midrule
\rowcolor{tblours}\textcolor{tbloursink}{\textbf{GeoMean}} & \textcolor{tbloursink}{\textbf{\ptthree{0.5721}}} & \textcolor{tbloursink}{\textbf{\ptthree{0.5734}}} & \textcolor{tbloursink}{\textbf{\ptthree{0.5614}}} & \textcolor{tbloursink}{\textbf{\ptthree{0.5396}}} & \textcolor{tbloursink}{\textbf{\ptthree{0.6471}}} & \textcolor{tbloursink}{\textbf{\ptthree{0.6337}}} & \textcolor{tbloursink}{\textbf{\ptthree{0.6070}}} & \textcolor{tbloursink}{\textbf{\ptthree{0.6023}}} \\
\textbf{Stage~1 only} & \multicolumn{2}{c}{0.621} & \multicolumn{2}{c}{0.606} & \multicolumn{2}{c}{0.726} & \multicolumn{2}{c}{0.665} \\
\bottomrule
\end{tabularx}
\par\vspace{3pt}\noindent\raggedright
{\footnotesize Shared / fixed-$U^0$ private-$R$ GMs (BOS, MID): MXFP8 $0.9645$, $0.9497$; NVFP4 $0.9424$, $0.9347$. Ratio of GM KL to standard format (Shared / Standard, from Standard / Fixed fast GM $0.228$, $0.218$ on MXFP8 and $0.186$, $0.169$ on NVFP4): MXFP8 $2.51\times$ (BOS), $2.58\times$ (MID); NVFP4 $3.47\times$ (BOS), $3.59\times$ (MID).}
\end{table}

\FloatBarrier
\subsection{H20 Prefill Latency, Component Isolation, Coverage Frontier, and Sequence-Length Scaling}\label{app:eval-speed}
\begingroup\setlength{\intextsep}{4pt plus 1pt minus 1pt}

At batch~1 and $M = 4{,}096$, our deployment cuts H20 prefill latency by about $5\%$ in geometric mean against symmetrically producer-fused standard FP8 ($0.9496$, 95\% CI $[0.9495, 0.9497]$, 8/8 models on both GPUs; Table~\ref{tab:app-e3}; fused standard runs at $0.9961\times$ unfused concat, and speedups persist with KV-cache population and output head enabled).
Component isolation confirms a clean split: fixed fast supplies the arithmetic saving, shared activation mixing ($0.9899\times$) and upstream fusion ($0.9940\times$) trim transform overhead, and Stage~1 row scaling adds negligible cost ($\num[round-mode=places,round-precision=4]{0.99981}\times$ vs.\ an unscaled fixed-fast kernel without row-scale ops, with Stage~2 gauges matching Stage~1 at $\num[round-mode=places,round-precision=4]{0.99997}\times$).
Packed projection weights use exact $\pttwo{1.7500}\times$ standard FP8 projection storage, and offline calibration and solving take $19.8$--$28.1$~s in-process per model (Table~\ref{tab:app-e3}).

\begin{table}[!htbp]
\centering
\caption{H20 batch-1 prefill latency ratios ($M = 4{,}096$; $< 1$ faster; vs.\ Fused = producer-fused standard FP8), component isolation, packed projection size (GiB, exact $1.75\times$ standard FP8), and in-process calibration and solve time (s).}
\label{tab:app-e3}
\footnotesize
\renewcommand{\arraystretch}{1.01}
\setlength{\tabcolsep}{3.5pt}
\begin{tabularx}{\textwidth}{l Y Y Y Y Y Y Y}
\toprule
\textbf{Model} & \textbf{vs.\ Fused} & \textbf{vs.\ Concat} & \textbf{Shared-A} & \textbf{Fusion} & \textbf{Stg.~1/Fix} & \textbf{Pack (GiB)} & \textbf{Cal+S (s)} \\
\midrule
OLMo2-7B & 0.9522 & 0.9492 & 0.9903 & 0.9948 & 0.9999 & 10.56 & 22.8 \\
Yi-6B & 0.9424 & 0.9383 & 0.9869 & 0.9937 & 0.9997 & 9.03 & 22.7 \\
Llama-3.1-8B & 0.9545 & 0.9506 & 0.9896 & 0.9940 & 0.9997 & 11.38 & 23.0 \\
Mistral-7B & 0.9506 & 0.9463 & 0.9887 & 0.9936 & 0.9997 & 11.38 & 23.1 \\
Falcon3-7B & 0.9588 & 0.9545 & 0.9920 & 0.9931 & 0.9998 & 10.84 & 19.8 \\
Qwen2.5-7B & 0.9695 & 0.9657 & 0.9914 & 0.9939 & 1.0000 & 10.64 & 19.9 \\
Qwen3-8B & 0.9464 & 0.9426 & 0.9892 & 0.9944 & 0.9996 & 11.32 & 24.7 \\
Qwen3-14B & 0.9233 & 0.9198 & 0.9913 & 0.9946 & 1.0001 & 21.54 & 28.1 \\
\midrule
\rowcolor{tblours}\textcolor{tbloursink}{\textbf{GM / Range}} & \textcolor{tbloursink}{\textbf{0.9496}} & \textcolor{tbloursink}{\textbf{0.9458}} & \textcolor{tbloursink}{\textbf{0.9899}} & \textcolor{tbloursink}{\textbf{0.9940}} & \textcolor{tbloursink}{\textbf{\num[round-mode=places,round-precision=4]{0.99981}}} & \textcolor{tbloursink}{\textbf{\pttwo{1.7500}$\times$}} & \textcolor{tbloursink}{\textbf{19.8--28.1}} \\
\bottomrule
\end{tabularx}
\end{table}

Table~\ref{tab:app-frontier-m} details the layer-coverage frontier (nested bit-reversal layer masks evaluated against producer-fused standard FP8 on a second physical H20 node, reproducing Table~\ref{tab:app-e3} at 100\% coverage: $0.9497\times$) and a separate sequence-length sweep across $M \in \{1{,}024, 4{,}096, 8{,}192\}$ (minor $M = 4{,}096$ differences from Table~\ref{tab:app-e3} reflect independent timing runs).
At every matched coverage, our gauges cut geometric-mean KL by roughly one third below fixed fast across all eight models at matched latency, and batch-1 prefill stays faster than fused standard FP8 across all nine tested $(M, \text{model})$ cells.

\begin{table}[!htbp]
\centering
\caption{Left: layer-coverage frontier (8 models, 64 books $\times$ one opening 4,096-token window; latency vs.\ fused standard FP8, KL ratio Ours/Fixed with 95\% CI). Right: H20 batch-1 sequence-length scaling vs.\ fused standard FP8 across $M \in \{1{,}024, 4{,}096, 8{,}192\}$.}
\label{tab:app-frontier-m}
\footnotesize
\renewcommand{\arraystretch}{1.06}
\setlength{\tabcolsep}{4pt}
\begin{tabularx}{\textwidth}{l c c X @{\hspace{14pt}} l c c c}
\toprule
\multicolumn{4}{c}{\textbf{Layer-Coverage Frontier (8 Models)}} & \multicolumn{4}{c}{\textbf{Sequence-Length Scaling (Latency vs.\ Fused Std)}} \\
\cmidrule(r){1-4}\cmidrule(l){5-8}
\textbf{Cov.} & \textbf{Ours Time} & \textbf{Fixed Time} & \textbf{Ours / Fixed KL [95\% CI]} & \textbf{Model} & \textbf{$M = 1{,}024$} & \textbf{$M = 4{,}096$} & \textbf{$M = 8{,}192$} \\
\midrule
50\% & 0.9751 & 0.9752 & 0.6409 [0.6288, 0.6529] & Llama-3.1-8B & 0.9179 & 0.9543 & 0.9583 \\
80\% & 0.9598 & 0.9599 & 0.6174 [0.6047, 0.6309] & Qwen2.5-7B & 0.9932 & 0.9694 & 0.9648 \\
100\% & 0.9497 & 0.9499 & 0.6206 [0.6047, 0.6362] & Qwen3-14B & 0.9582 & 0.9170 & 0.9474 \\
\bottomrule
\end{tabularx}
\end{table}
\endgroup

\clearpage
\section{Exponent Sensitivity and Two-Level Transfer}\label{app:stress}

Finally, we report the per-model exponent sweep behind Proposition~\ref{prop:minmax} and evaluate empirical transfer beyond one-level $\langle 2,2,2; 7\rangle$ multiplication to a two-level rank-48 scheme.

\subsection{Row-Scaling Exponent Sweep}\label{app:stress-o1}

Across all eight models (64 fresh books $\times$ 2 windows; Table~\ref{tab:app-o1-gamma}), minimax $\gamma = 1$ ($0.6318\times$ vs.\ fixed fast) outperforms square-root scaling $\gamma = 0.5$ ($0.6740\times$).
The intermediate exponent $\gamma = 0.75$ shows no reliable aggregate advantage over $\gamma = 1$ (95\% CI $[0.9781, 1.0052]$ crosses $1$ at matched latency) and substantially worsens KL on OLMo2-7B and Yi-6B.

\begin{table}[!htbp]
\centering
\caption{Per-model KL ratio of $\gamma = 0.75$ relative to deployed $\gamma = 1$ (64 books $\times$ 2 windows; $< 1$ favors $0.75$). Aggregate KL vs.\ fixed fast: $\gamma = 0.5$: 0.6740; $\gamma = 0.75$: 0.6263; $\gamma = 1$: 0.6318 (deployed).}
\label{tab:app-o1-gamma}
\footnotesize
\renewcommand{\arraystretch}{1.14}
\setlength{\tabcolsep}{2.5pt}
\begin{tabularx}{\textwidth}{l Y Y Y Y Y Y Y Y Y}
\toprule
\textbf{Ratio} & \textbf{OLMo2} & \textbf{Yi-6B} & \textbf{Llama3.1} & \textbf{Mistral} & \textbf{Falcon3} & \textbf{Qwen2.5} & \textbf{Qwen3-8} & \textbf{Qwen3-14} & \textbf{GeoMean} \\
\midrule
$\gamma = 0.75 / 1$ & 1.087 & 1.379 & 0.905 & 0.941 & 0.931 & 0.994 & 0.896 & 0.881 & \textbf{0.9913} \\
\bottomrule
\end{tabularx}
\par\vspace{3pt}\noindent\raggedright
{\footnotesize Aggregate $\gamma = 0.75 / \gamma = 1$ 95\% CI: $[0.9781, 1.0052]$, at matched fused H20 prefill latency.}
\end{table}

\FloatBarrier
\subsection{Empirical Transfer to Two-Level $\langle 4, 4, 4; 48 \rangle$ Fast Multiplication}\label{app:stress-twolevel}

All main-text experiments evaluate one-level $\langle 2,2,2; 7\rangle$ multiplication, which saves $1/8$ of block multiplications.
To test whether two-stage gauge conditioning transfers to deeper schemes, we apply $L_2$ row scaling plus bounded per-layer $\mathrm{SL}(4)^3$ calibration to the rational non-commutative rank-48 $\langle 4,4,4; 48\rangle$ algorithm \citep{Fawzi_2022,novikov2025alphaevolve,dumas2025non,dumas2026more}, which replaces 64 block multiplications with 48 (saving $1/4$ of block multiplications).
Across four models and two FP32-emulated FP8 formats on 64 fresh PG-19 books (opening 1,024-token window), two-stage conditioning beats unconditioned rank-48 multiplication in all 8 of 8 model--format cells, reducing KL to $\ptthree{0.1554}$--$\ptthree{0.8162}\times$ (Table~\ref{tab:app-twolevel}).
Under emulated Hopper FP8, divisibility by 512 restricts rank-48 wrapping on OLMo2-7B to $128/224$ projections, while all other cells wrap 100\% of body linear layers.

\begin{table}[!htbp]
\centering
\caption{Empirical transfer of per-layer $\mathrm{SL}(4)^3$ two-stage conditioning to two-level $\langle 4,4,4; 48\rangle$ fast multiplication relative to unconditioned rank-48 fast multiplication (64 fresh PG-19 books, opening 1,024-token window, FP32 emulation; $< 1$ favors our method).}
\label{tab:app-twolevel}
\footnotesize
\renewcommand{\arraystretch}{1.14}
\setlength{\tabcolsep}{4pt}
\begin{tabularx}{\textwidth}{l Y Y Y}
\toprule
\textbf{Model} & \textbf{Hopper FP8 (act.\ $1 \times 128$)} & \textbf{MXFP8 Ceil (act.\ $1 \times 32$)} & \textbf{Wrapped (Hopper / MXFP8)} \\
\midrule
OLMo2-7B & 0.3252 & 0.1554 & 128/224 \;/\; 224/224 \\
Mistral-7B & 0.4983 & 0.4952 & 224/224 \;/\; 224/224 \\
Llama-3.1-8B & 0.6070 & 0.6672 & 224/224 \;/\; 224/224 \\
Qwen3-8B & 0.8162 & 0.6748 & 252/252 \;/\; 252/252 \\
\bottomrule
\end{tabularx}
\end{table}

\end{document}